%% file: pinbeat.tex
\pdfoutput=1
\documentclass[letterpaper,twocolumn,10pt]{article}
\PassOptionsToPackage{hyphens}{url}
\usepackage{usenix-2020-09}

\usepackage{times}
\usepackage{amsmath,amssymb}
\usepackage{bm}
\usepackage{graphicx}
\usepackage{booktabs}
\usepackage{tabularx}
\usepackage[textfont={it}, font={small,bf}]{caption}
\usepackage{subcaption}
\usepackage{balance}
\usepackage{placeins}
\input{commands}

\usepackage{hyperref}
\hypersetup{linkcolor={blue!70!black}}

\usepackage{titling}
\usepackage[small, compact]{titlesec}
\usepackage[textfont={it}, font={small,bf}]{caption}
\AtBeginDocument{%
  \setlength{\abovedisplayskip}{4pt plus 1pt minus 1pt}%
  \setlength{\belowdisplayskip}{4pt plus 1pt minus 1pt}%
  \setlength{\abovedisplayshortskip}{3pt plus 1pt minus 1pt}%
  \setlength{\belowdisplayshortskip}{3pt plus 1pt minus 1pt}%
}

\begin{document}

\title{\resizebox{\textwidth}{!}{\Large \bf \textsc{PinBeat}: Optimizing AI Kernel Performance with Power-Centric Execution Planning}}
\author{%
  \fontsize{10.5}{13}\selectfont
  {\rm Ruofan Wu}\textsuperscript{1}\hspace{0.75em}%
  {\rm Shangdao Li}\textsuperscript{1}\hspace{0.75em}%
  {\rm Jae-Won Chung}\textsuperscript{1}\hspace{0.75em}%
  {\rm Bhargava Gopireddy}\textsuperscript{2}\hspace{0.75em}%
  {\rm Shlok Agarwal}\textsuperscript{2}\hspace{0.75em}%
  {\rm Zephan Sanghani}\textsuperscript{3}\\
  \fontsize{10.5}{13}\selectfont
  {\rm Jeff J. Ma}\textsuperscript{1}\hspace{0.75em}%
  {\rm Helen Ngo}\textsuperscript{2}\hspace{0.75em}%
  {\rm Deepak Narayanan}\textsuperscript{2}\hspace{0.75em}%
  {\rm Sachin Idgunji}\textsuperscript{2}\hspace{0.75em}%
  {\rm Mosharaf Chowdhury}\textsuperscript{1}\\[0.35em]
  \fontsize{10.5}{13}\selectfont
  \textsuperscript{1}\textit{University of Michigan}\qquad
  \textsuperscript{2}\textit{NVIDIA}\qquad
  \textsuperscript{3}\textit{Cornell University}%
}
\date{}
\maketitle

\begin{abstract}
\input{sections/abstract}
\end{abstract}

\input{sections/introduction}
\input{sections/background}
\input{sections/motivation.tex}
\input{sections/design}

\input{sections/implementation}
\input{sections/evaluation}
\input{sections/related-work}
\input{sections/conclusion}

\balance
\bibliographystyle{plain}
\bibliography{ref}

\clearpage
\nobalance
\appendix
\makeatletter
\setlength{\@fptop}{0pt}
\setlength{\@fpsep}{\floatsep}
\setlength{\@fpbot}{0pt plus 1fil}
\makeatother
\input{sections/appendices}

\end{document}

%% file: commands.tex
\usepackage{amsthm,amsfonts}
\usepackage{xspace}
\usepackage{xcolor}
\usepackage{colortbl}
\usepackage[inline]{enumitem}
\usepackage{tikz}
\usetikzlibrary{positioning,fit,calc}

\theoremstyle{plain}

\theoremstyle{definition}

\newtheorem*{defi*}{Definition}

\definecolor{commentgreen}{rgb}{0, 0.5, 0}
\definecolor{cfggray}{gray}{0.9}

\usepackage{collcell}
\definecolor{heatgood}{RGB}{136,180,211}
\definecolor{heatbad}{RGB}{204,110,89}
\newcommand{\heatfloor}{0.03}
\newcommand{\heatmax}{80}
\newcommand{\heatscale}[1]{%
  \foreach \hcol/\hbest/\hworst in {#1}{%
    \expandafter\xdef\csname heatbest\hcol\endcsname{\hbest}%
    \expandafter\xdef\csname heatworst\hcol\endcsname{\hworst}%
  }%
}
\newcolumntype{H}[1]{>{\collectcell{\heatcell{#1}}}r<{\endcollectcell}}
\newcommand{\heatcell}[2]{%
  \ifcsname heatbest#1\endcsname
    \edef\heatB{\csname heatbest#1\endcsname}%
    \edef\heatW{\csname heatworst#1\endcsname}%
    \edef\heatT{\fpeval{round(max(-1, min(1,
      (#2 - (\heatB + \heatW)/2)
      / (((\heatW >= \heatB) ? 1 : -1)
         * max(abs(\heatW - \heatB)/2, \heatfloor * abs(\heatB + \heatW)/2)))), 4)}}%
    \edef\heatP{\fpeval{round(\heatmax*abs(\heatT), 1)}}%
    \ifdim\heatT pt>0pt \def\heatC{heatbad}\else\def\heatC{heatgood}\fi
    \edef\heatDo{\noexpand\cellcolor{\heatC!\heatP!white}}\heatDo
  \fi
  #2%
}
\usepackage[
  ruled,
  vlined,
  linesnumbered,
]{algorithm2e}
\DontPrintSemicolon{}
\SetKwComment{Comment}{$\triangleright$\ }{}

\SetCommentSty{mycommfont}

\let\oldnl\nl
\newcommand{\nonl}{\renewcommand{\nl}{\let\nl\oldnl}}

\newcommand*\blackcircled[1]{\tikz[baseline=(char.base)]{
  \node[shape=circle,draw,fill=black,inner sep=0pt] (char) {\textcolor{white}{#1}};}}

\newcommand{\insightbox}[2]{%
\par\smallskip\noindent
\setlength{\fboxsep}{5pt}%
\setlength{\fboxrule}{0.5pt}%
\fcolorbox{black!45}{black!5}{%
  \parbox{\dimexpr\linewidth-2\fboxsep-2\fboxrule\relax}{%
    \textbf{#1.} #2%
  }%
}\par\smallskip
}

\newcommand{\principle}[2]{\insightbox{Principle #1}{#2}}

\usepackage{listings}
\usepackage{zi4}
\usepackage{tcolorbox}
\definecolor{codeKeyword}{HTML}{1E5AA8}
\definecolor{codeType}{HTML}{0E6B5C}
\definecolor{codeComment}{HTML}{6B7280}
\lstdefinestyle{figcode}{
  language=C++,
  basicstyle=\fontsize{7.7}{9.4}\selectfont\ttfamily,
  frame=none,
  numbers=none,
  xleftmargin=0pt,
  xrightmargin=0pt,
  keywordstyle=\color{codeKeyword}\bfseries,
  keywordstyle=[2]\color{codeType},
  morekeywords=[2]{list,Dim,Dim2,DomainBind,WorkerBind},
  emph={LogicalOrder,PhysicalBinding},
  emphstyle=\bfseries,
  commentstyle=\color{codeComment},
  aboveskip=0pt,
  belowskip=0pt,
}
\newtcolorbox{codebox}{colback=white, colframe=black, boxrule=0.6pt, arc=3pt,
  left=4.5pt, right=4pt, top=3pt, bottom=3pt, boxsep=0pt,
  before skip=0pt}
\definecolor{stageTiling}{HTML}{FFF2CC}
\definecolor{stageOrdering}{HTML}{E8DEF8}
\definecolor{stageBinding}{HTML}{F9DFDF}
\newcommand{\codehl}[2]{{\setlength{\fboxsep}{0.9pt}\kern-\fboxsep\colorbox{#1}{\vphantom{Ap}#2}\kern-\fboxsep}}

\newenvironment{denseitemize}{
  \begin{itemize}[topsep=1pt, partopsep=0pt, leftmargin=1.5em]
    \setlength{\itemsep}{1pt}
    \setlength{\parskip}{0pt}
    \setlength{\parsep}{0pt}
  }{\end{itemize}}

\newenvironment{denseenum}{
  \begin{enumerate}[topsep=1pt, partopsep=0pt, leftmargin=1.5em]
    \setlength{\itemsep}{1pt}
    \setlength{\parskip}{0pt}
    \setlength{\parsep}{0pt}
  }{\end{enumerate}}

\def\eg{{e.g.}}

%% file: sections/abstract.tex
Modern AI workloads often hit GPU power limits before reaching peak compute throughput or memory bandwidth, forcing the GPU to throttle its clock frequency.
In this regime, a kernel with fewer cycles is \emph{not} necessarily faster; performance depends on both \emph{cycle count} and \emph{operating frequency}.
Existing deep learning compilers and kernel libraries, however, take a cycle-centric view and optimize for cycle count alone.
While cycle count is set by the slowest hardware compute and memory pipeline, power draw, which determines frequency, aggregates activity across all pipelines.
As a result, cycle-centric approaches cannot reason about both and often pick kernels that are faster on paper but slower in practice.

We present \textsc{PinBeat}, a power-centric kernel optimization and execution system.
Its cycle--power cost model accounts for cycle count alongside average and transient power draw, letting an analytical planner optimize for actual execution time without costly on-device autotuning.
\textsc{PinBeat} decouples kernel scheduling from operator computation and hardware details, enabling the planner to generalize across operators and GPU generations.
After planning, a dynamic in-kernel scheduler executes the chosen plan while adapting at runtime to each GPU instance's physical SM layout.
Compared to state-of-the-art libraries and compilers on NVIDIA GB200 and Rubin GPUs, \textsc{PinBeat} improves operator performance by $1.28\times$ on average (up to $5.55\times$) and reduces end-to-end prefill latency by $1.17\times$ on average (up to $1.42\times$).

%% file: sections/introduction.tex
\section{Introduction}

\looseness=-1
Modern AI workloads often exhaust the GPU's power budget before its peak compute throughput or memory bandwidth~\cite{power-roofline-micro26,input-power-scw24,he-blog24,inci-mlenergy-tutorial25}.
Once the GPU hits its power limit (e.g., thermal design power or TDP), its power controller throttles the operating frequency.
Even large, compute-bound GEMM kernels then fall well short of theoretical peak FLOPs~\cite{power-roofline-micro26,input-power-scw24,he-blog24}---for example, around 60\% on an NVIDIA GB200 (\S\ref{sec:motivation-mismatch}).

However, existing deep learning (DL) compilers and kernel libraries~\cite{cutlass-github,deepgemm-github,flashattention4-mlsys26,flashinfer-mlsys25,triton-mapl19,tilelang-iclr26} continue to optimize for \emph{cycle efficiency} because they assume fewer execution cycles yield lower latency.
Recent advances in kernel optimization, from fine-grained instruction pipelining~\cite{pipethreader-osdi25,flashattention4-mlsys26,twill-osdi26} to kernel fusion and megakernels~\cite{flashattention-neurips22,welder-osdi23,pytorch2-asplos24,mirage-osdi25,tritondistributed-arxiv25,mpk-osdi26,event-tensor-mlsys26,cross-sm-fusion-sosp26}, all saturate compute or memory bandwidth to maximize cycle efficiency, even when power is the actual bottleneck.

We observe that \emph{cycle efficiency does not equal performance} (\S\ref{sec:motivation-mismatch}).
Wall-clock latency depends on both cycle count and \emph{operating frequency}, which in turn depends on the workload's \emph{power demand}.
Although cycle count and power demand come from the same hardware activity, they aggregate that activity differently.
Because a kernel concurrently drives multiple compute and data-movement pipelines (e.g., tensor core compute, HBM$\rightarrow$L2, L2$\rightarrow$SM, cross-die interconnect), its cycle count follows the \emph{maximum} across them (i.e., the critical path), whereas its power demand follows their \emph{sum}.
Today's cycle-centric optimizations ignore this \emph{max-versus-sum asymmetry} and leave significant performance on the table.

We identify two guiding principles for closing this gap (\S\ref{sec:motivation-case-studies}).
First, cycle count and power demand can trade off, so saturating the hardware is not always optimal.
For a GEMM kernel on GB200, reducing active SMs from 152 to 128 avoids power spikes that trigger heavy throttling, letting the GPU sustain a higher frequency and run 5\% faster than the best CUTLASS kernel.
Second, power demand separates schedules that are otherwise cycle-equivalent.
As long as a compute-bound kernel hides data movement behind compute, schedules with different tile traversal orders, cluster shapes, and die placements take nearly the same number of cycles.
However, their data-movement power differs widely, shifting sustained frequency and changing latency by up to 21\%.

These principles call for a \emph{power-centric view} of kernel optimization, which we realize in \textsc{PinBeat} (\S\ref{sec:design}).
\textsc{PinBeat} is a kernel optimization and execution system that jointly reasons about cycle efficiency and power demand to select high-performing execution plans for a given operator and GPU.
It separates a \emph{static planning} phase, where an analytical cycle--power cost model ranks candidate plans without on-device tuning, from a \emph{dynamic runtime} phase, where an in-kernel scheduler executes the chosen plan on the target GPU.

During static planning, \textsc{PinBeat} decouples scheduling from both operator-specific computation and GPU-specific hardware details.
Its \emph{kernel execution abstraction} expresses any tiled operator in three stages: tiling decomposes it into work units, logical ordering sets their execution order and thus L2 reuse, and physical binding maps them onto dies, clusters, and SMs.
Because only tiling is operator-specific, the planner uniformly generates candidate plans and derives their compute and memory activity across operators.
Its one-time offline \emph{hardware profile} captures device topology, L2 capacity, per-tier energy costs, and power--frequency response, so the planner ports across GPU generations.

Given candidate execution plans and the hardware profile, \textsc{PinBeat}'s \emph{cycle--power cost model} ranks each plan's execution time.
A plan runs faster when it needs fewer cycles, spends less energy moving data so the GPU can sustain a higher clock, and draws power evenly to avoid spikes that trigger extra throttling.
The model captures all three, estimating data movement across HBM, dies, and L2 with closed-form formulas rather than cache simulation.
The planner then discards candidates that provably cannot beat the current best, finding the best plan without running any of them on the GPU.

Finally, \textsc{PinBeat}'s runtime separates what each tile computes from when and where it runs.
It takes a precompiled GPU function that computes a \emph{single} tile of each operator and leaves tile order and placement to a lightweight scheduler inside the kernel.
At launch, the scheduler reads the chosen schedule, discovers the GPU's SM-to-die mapping, which varies across devices, and distributes tiles accordingly.
Therefore, running the same operator on a different GPU instance or with a different schedule requires no recompilation.

\textsc{PinBeat} reuses tile functions from existing kernel libraries, including CUTLASS~\cite{cutlass-github}, FlashAttention-4~\cite{flashattention4-mlsys26}, and FlashInfer~\cite{flashinfer-mlsys25}, and plugs into vLLM~\cite{vllm-sosp23} for end-to-end inference.
We evaluate \textsc{PinBeat} on NVIDIA GB200 and Rubin GPUs across key operators and end-to-end workloads spanning dense, MoE, and hybrid state-space LLMs (Llama-3.1~\cite{llama3-arxiv24}, Qwen-3.6~\cite{qwen36-hf26}, Qwen-3.8~\cite{qwen38-hf26}, Nemotron-3.5~\cite{nemotron35-bolt-report26}) as well as CNN operators (ResNet~\cite{resnet-cvpr16}).
Compared to state-of-the-art vendor libraries, heuristic kernel libraries, and autotuning compilers, \textsc{PinBeat} improves power-constrained operator performance by $1.21\times$ on average (up to $3.87\times$).
As \textsc{PinBeat}'s power-centric optimization view is a superset of cycle-centric optimization, it also improves non-power-constrained operator performance by $1.72\times$ on average (up to $5.55\times$).
Integrated into vLLM, \textsc{PinBeat} reduces end-to-end prefill latency by $1.17\times$ on average (up to $1.42\times$).
With zero on-device tuning, it cuts up to 13 GPU-hours of autotuning down to at most 758\,ms on the CPU for planning.

In summary, we make the following contributions:
\begin{denseitemize}
    \item We show that cycle efficiency does not equal performance on power-limited GPUs (\S\ref{sec:motivation}).
    \item We build \textsc{PinBeat}, which selects kernel execution plans analytically with a cycle--power cost model (\S\ref{sec:design}).
    \item We evaluate \textsc{PinBeat} on GB200 and Rubin GPUs, showing operator and end-to-end speedups with negligible planning overhead (\S\ref{sec:eval}).
\end{denseitemize}

%% file: sections/background.tex
\section{Background}
\label{sec:background}

We begin by introducing the hardware architecture and software execution model of modern GPUs (\S\ref{sec:background-gpu}) and how they manage power and frequency (\S\ref{sec:background-power}).
We then review existing cycle-centric kernel optimizations (\S\ref{sec:background-cycle}).

\subsection{GPU Architecture and Execution Model}
\label{sec:background-gpu}

\begin{figure}[t]
    \centering
    \includegraphics[width=\linewidth]{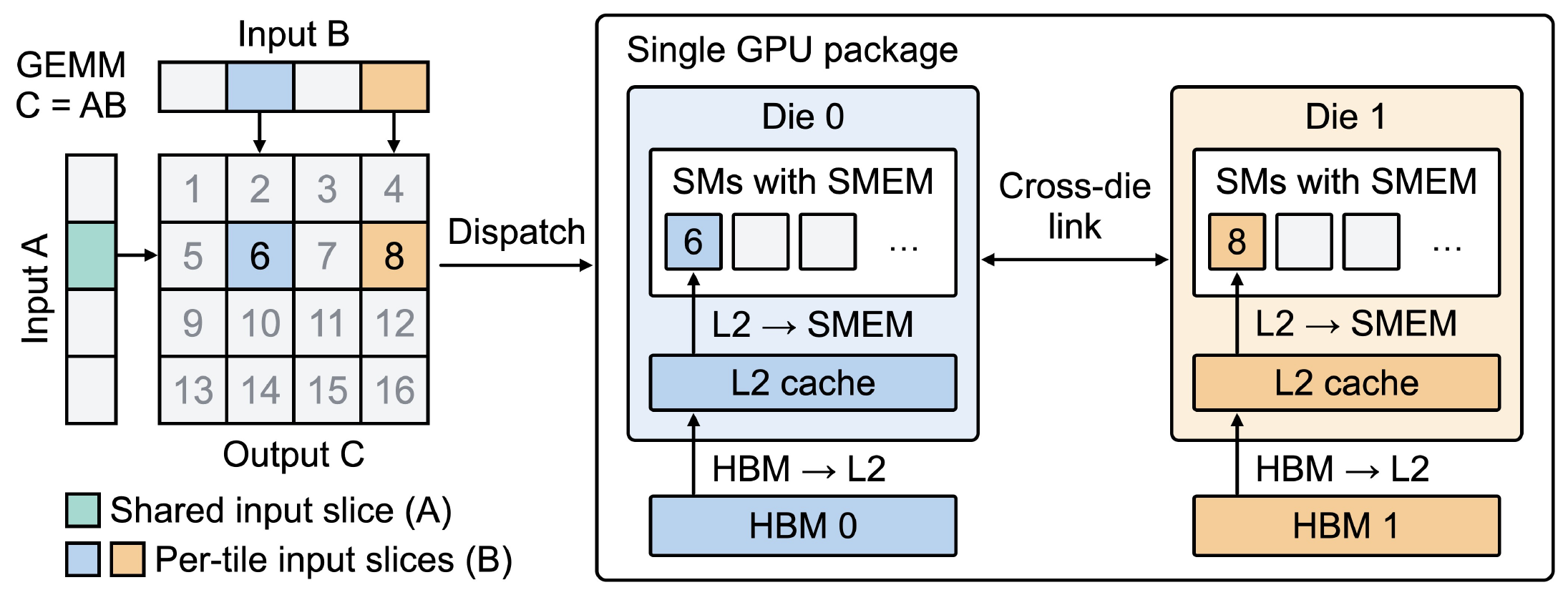}
    \caption{Tile-based execution for GEMM (left) dispatched onto a dual-die GPU (right).}
    \label{fig:tile-and-gpu}
\end{figure}

\begin{table}[t]
\centering
\caption{Microbenchmarked latency, throughput, and per-stage energy cost of each hardware pipeline on an NVIDIA GB200 GPU at 1200\,MHz reference clock. Values may vary slightly in practice.}
\label{tab:pipeline-costs}
\small
\begin{tabular}{@{}lrr@{\,}lr@{\,}l@{}}
\toprule
\textbf{Pipeline} & \textbf{Cycles} & \multicolumn{2}{r}{\textbf{Throughput}} & \multicolumn{2}{r@{}}{\textbf{Energy}} \\
\midrule
FP8 MMA & 520 & 2.94 & PFLOP/s & 0.25 & pJ/FLOP \\
SMEM $\rightarrow$ Core & 33 & 23.2 & TB/s & 4.5 & pJ/byte \\
Local L2 $\rightarrow$ SMEM & 233 & 17.4 & TB/s & 24.4 & pJ/byte \\
Cross-die link$^*$ & 241 & 4.8 & TB/s & 55.2 & pJ/byte \\
HBM $\rightarrow$ Local L2$^*$ & 214 & 6.7 & TB/s & 57.1 & pJ/byte \\
\bottomrule
\multicolumn{6}{@{}l@{}}{\footnotesize $^*$Stacked incrementally on Local L2 $\rightarrow$ SMEM depending on data path.}
\end{tabular}
\end{table}

\paragraph{Hardware architecture.}
Modern datacenter GPUs, such as the NVIDIA GB200 and Rubin (VR NVL72) GPUs, integrate two compute \emph{dies} connected by a cross-die link~\cite{blackwell-arch,rubin-blog26} (Figure~\ref{fig:tile-and-gpu}, right).
Each die contains SMs that share a local L2 cache backed by the die's local HBM, while each SM has its own compute cores and shared memory (SMEM).
A small group of physically nearby SMs can form a \emph{cluster}, allowing the hardware copy engine to fetch data from L2 once and broadcast (\emph{multicast}) it to all SMs in the cluster simultaneously~\cite{hopper-blog22}.
During execution, data moves from HBM to L2 and then to SMEM before reaching the compute cores.
Because physical memory is interleaved across both dies' HBM, accessing data stored on the other die must cross the cross-die link.
As Table~\ref{tab:pipeline-costs} shows, compute and SMEM accesses are inexpensive, whereas moving data farther costs much more energy~\cite{accelwattch-micro21,wattchmen-ics26}; a cross-die or HBM transfer adds over $2\times$ the per-byte energy of a local L2 read and over $10\times$ that of an SMEM read.

\paragraph{Software execution model.}
By default, software does not manage the two dies explicitly; instead, it sees a unified pool of SMs and a single logical address space~\cite{blackwell-arch}.
To execute an operator such as GEMM ($C = AB$), a kernel partitions the output tensor into rectangular \emph{tiles}~\cite{cutlass-github,triton-mapl19,tilelang-iclr26} (Figure~\ref{fig:tile-and-gpu}, left).
Each tile is computed by a \emph{thread block} running on an SM, which iteratively loads the required slices of the input tensors into its SMEM.
Output tiles along the same dimension naturally share inputs. For example, in GEMM, tiles in the same row of $C$ reuse the same slice of input tensor $A$, while tiles in the same column reuse the same slice of $B$.
Multiple thread blocks can also cooperatively compute an output tile and be co-scheduled on a cluster, using multicast to load shared input slices and avoid redundant L2 reads~\cite{cutlass-github,deepgemm-github,flashattention4-mlsys26}.
Finally, the kernel defines a logical traversal order over the output tiles (e.g., row-by-row in GEMM). Because a kernel typically has more thread blocks than SMs, the GPU dispatches them in that order across the SM pool in batches called \emph{waves}~\cite{cutlass-github,deepgemm-github}.

\subsection{GPU Power Management}
\label{sec:background-power}
To ensure hardware reliability and streamline power delivery planning, GPUs enforce power limits over various time windows~\cite{power-stabilization-arxiv25,nvml}.
Modern AI workloads often exhaust this GPU power budget before reaching its peak compute throughput or memory bandwidth~\cite{power-roofline-micro26,input-power-scw24,he-blog24,inci-mlenergy-tutorial25}.
When a workload's aggregate power demand exceeds these limits, the hardware power controller dynamically throttles the GPU's operating frequency to keep power consumption within budget.
Over longer windows (e.g., 1 second), it enforces \emph{average power} limits, such as TDP.
A workload that constantly invokes energy-intensive operations forces the GPU to run at a lower sustained frequency~\cite{input-power-scw24,power-roofline-micro26,he-blog24}.
Over shorter windows, it enforces peak power limits which react aggressively to \emph{transient power spikes}~\cite{power-stabilization-arxiv25,pacer-arxiv26}.
As a result, a workload with high instantaneous power triggers heavier frequency throttling than a smoother one with the same average power.

\subsection{Cycle-Centric Kernel Optimization}
\label{sec:background-cycle}

Existing deep learning compilers and kernel libraries~\cite{cutlass-github,deepgemm-github,flashattention4-mlsys26,flashinfer-mlsys25,triton-mapl19,tilelang-iclr26} are built around a \emph{cycle-centric} mental model, where maximizing \emph{cycle efficiency}---minimizing the number of execution cycles---is treated as synonymous with minimizing latency.
The number of cycles is governed by the \emph{critical path} of the kernel's execution.
In other words, among all the parallel hardware pipelines invoked by the kernel including compute cores and various memory transfers within and between dies (\S\ref{sec:background-gpu}), the one that takes the \emph{maximum} number of cycles is the bottleneck that determines the total cycle count.
Therefore, conventional optimizations focus on shortening this critical path and keeping the bottleneck resource fully saturated.
For example, fine-grained instruction pipelining~\cite{pipethreader-osdi25,flashattention4-mlsys26,twill-osdi26} hides data movement behind computation; similarly, kernel fusion and megakernels~\cite{flashattention-neurips22,welder-osdi23,pytorch2-asplos24,mirage-osdi25,tritondistributed-arxiv25,mpk-osdi26,event-tensor-mlsys26,cross-sm-fusion-sosp26} eliminate idle periods and hide intermediate memory traffic.

%% file: sections/motivation.tex
\section{Cycle Efficiency \texorpdfstring{$\bm{\neq}$}{!=} Performance}
\label{sec:motivation}

In this section, we motivate why kernel optimization needs a power-centric view.
We first explain the mismatch between cycle efficiency and actual performance (\S\ref{sec:motivation-mismatch}), and then derive two guiding principles from two case studies (\S\ref{sec:motivation-case-studies}).

\begin{table*}[t]
    \centering
    \scriptsize
    \setlength{\aboverulesep}{0pt}\setlength{\belowrulesep}{0pt}
    \renewcommand{\arraystretch}{1.05}
    \setlength{\tabcolsep}{3.2pt}
    \caption{Cycle count, power demand, and actual performance of schedules for an FP8 GEMM ($A_{8192\times 8192}B_{8192\times 2560}$) on GB200 (iso-frequency at 1200\,MHz). Within each column, blue marks better and red marks worse values.}
    \label{tab:tradeoff}
    \begin{tabular}{@{\hspace{3pt}}>{\columncolor{cfggray}[3pt][3pt]}c@{\hspace{6pt}}>{\columncolor{cfggray}[3pt][3pt]}r@{\hspace{6pt}}>{\columncolor{cfggray}[3pt][3pt]}r@{\hspace{3pt}\hspace{\tabcolsep}}H{1}H{2}H{3}H{4}H{5}H{6}|H{7}H{8}}
        \toprule
        \multicolumn{3}{@{\hspace{3pt}}c@{\hspace{3pt}\hspace{\tabcolsep}}}{Configuration} & \multicolumn{2}{c}{Cycle count} & \multicolumn{4}{c|}{Power demand} & \multicolumn{2}{c}{Actual performance} \\
        \cmidrule(r){1-3} \cmidrule(lr){4-5} \cmidrule(lr){6-9} \cmidrule(l){10-11}
        \multicolumn{1}{@{\hspace{3pt}}c@{\hspace{6pt}}}{ID} & \multicolumn{1}{r@{\hspace{6pt}}}{Cluster} & \multicolumn{1}{r@{\hspace{3pt}\hspace{\tabcolsep}}}{SMs} & \multicolumn{1}{r}{Waves}
        & \multicolumn{1}{r}{Iso-freq.\ time ($\mu$s)}
        & \multicolumn{1}{r}{HBM (MB)}
        & \multicolumn{1}{r}{Cross-die (MB)}
        & \multicolumn{1}{r}{L2 traffic (MB)}
        & \multicolumn{1}{r|}{Iso-freq.\ power (W)}
        & \multicolumn{1}{r}{Freq.\ (MHz)}
        & \multicolumn{1}{r}{Time ($\mu$s)} \\
        \midrule
        \noalign{\heatscale{1/5/5, 2/145.6/147.6, 3/103.9/163.3, 4/27.6/156.9, 5/646.5/1265.3, 6/863.5/915.3, 7/1543.7/1419.3, 8/109.7/120.4}}
        1 & $2{\times}1$ & 152 & 5 & 147.6 & 104.7 & 77.5 & 1192.2 & 911.9 & 1419.3 & 120.2 \\
        2 & $2{\times}1$ & 128 & 5 & 146.2 & 105.0 & 77.3 & 1265.3 & 895.6 & 1483.8 & 114.5 \\
        3 & $2{\times}2$ & 128 & 5 & 145.6 & 103.9 & 27.6 & 646.5 & 863.5 & 1543.7 & 109.7 \\
        4 & $2{\times}2$ & 144 & 5 & 146.8 & 163.3 & 156.9 & 797.0 & 915.3 & 1436.1 & 120.4 \\
        \bottomrule
    \end{tabular}

    \vspace{4pt}
    \setlength{\tabcolsep}{2.4pt}
    \caption{Same metrics and shading as Table~\ref{tab:tradeoff} for $A_{8192\times 8192}B_{8192\times 14336}$ (iso-frequency at 1050\,MHz to avoid throttling on Schedule~5). Order is the inner traversal dimension (\texttt{s8}: 8-tile swizzling; \texttt{die}: $M$-split pinned per die).}
    \label{tab:tiebreaker}
    \begin{tabular}{@{\hspace{3pt}}>{\columncolor{cfggray}[3pt][3pt]}c@{\hspace{6pt}}>{\columncolor{cfggray}[3pt][3pt]}r@{\hspace{6pt}}>{\columncolor{cfggray}[3pt][3pt]}r@{\hspace{6pt}}>{\columncolor{cfggray}[3pt][3pt]}l@{\hspace{3pt}\hspace{\tabcolsep}}H{1}H{2}H{3}H{4}H{5}H{6}|H{7}H{8}}
        \toprule
        \multicolumn{4}{@{\hspace{3pt}}c@{\hspace{3pt}\hspace{\tabcolsep}}}{Configuration} & \multicolumn{2}{c}{Cycle count} & \multicolumn{4}{c|}{Power demand} & \multicolumn{2}{c}{Actual performance} \\
        \cmidrule(r){1-4} \cmidrule(lr){5-6} \cmidrule(lr){7-10} \cmidrule(l){11-12}
        \multicolumn{1}{@{\hspace{3pt}}c@{\hspace{6pt}}}{ID} & \multicolumn{1}{r@{\hspace{6pt}}}{Cluster} & \multicolumn{1}{r@{\hspace{6pt}}}{SMs} & \multicolumn{1}{l@{\hspace{3pt}\hspace{\tabcolsep}}}{Order} & \multicolumn{1}{r}{Waves}
        & \multicolumn{1}{r}{Iso-freq.\ time ($\mu$s)}
        & \multicolumn{1}{r}{HBM (MB)}
        & \multicolumn{1}{r}{Cross-die (MB)}
        & \multicolumn{1}{r}{L2 traffic (MB)}
        & \multicolumn{1}{r|}{Iso-freq.\ power (W)}
        & \multicolumn{1}{r}{Freq.\ (MHz)}
        & \multicolumn{1}{r}{Time ($\mu$s)} \\
        \midrule
        \noalign{\heatscale{1/24/28, 2/767.4/899, 3/301.5/2702.9, 4/179.4/1863, 5/3786.9/6745.4, 6/769.6/1148.6, 7/1592.6/1099.2, 8/589/745.7}}
        5 & $2{\times}1$ & 152 & $N$ & 24 & 767.4 & 2702.9 & 1863.0 & 6624.9 & 1148.6 & 1099.2 & 745.7 \\
        6 & $2{\times}1$ & 152 & $N$ (s8) & 24 & 768.0 & 655.4 & 600.3 & 6745.4 & 929.7 & 1316.8 & 627.5 \\
        7 & $2{\times}2$ & 144 & $M$ & 25 & 799.3 & 783.1 & 911.4 & 4583.9 & 900.5 & 1334.0 & 636.0 \\
        8 & $2{\times}1$ & 152 & $M$ (die) & 24 & 769.7 & 301.5 & 179.4 & 5139.0 & 867.1 & 1389.5 & 589.0 \\
        9 & $2{\times}2$ & 128 & $M$ (die) & 28 & 899.0 & 320.8 & 200.2 & 3786.9 & 769.6 & 1592.6 & 598.4 \\
        \bottomrule
    \end{tabular}
    \vspace{0.05in}
\end{table*}

\subsection{Cycle Efficiency--Performance Mismatch}
\label{sec:motivation-mismatch}

Even when a kernel maximizes cycle efficiency, it can still fall far short of peak hardware performance.
On an NVIDIA GB200 GPU, compute-saturating GEMM kernels reach only around 60\% of the chip's 5.0\,PFLOP/s theoretical peak (\S\ref{sec:motivation-case-studies}).
Their compute pipelines stay busy and data movement is hidden, yet a large fraction of peak throughput is missing.

This shortfall happens because power limits throttle the GPU's operating frequency (\S\ref{sec:background-power}).
A lower frequency makes each cycle take longer in wall-clock time.
In the earlier GB200 case, sustained frequency falls as low as 1,099\,MHz, just 53\% of GB200's 2,062\,MHz maximum.
Thus, power---not compute or memory---is the ultimate bottleneck to reaching peak performance~\cite{power-roofline-micro26,inci-mlenergy-tutorial25}.
That frequency gap is where the missing performance hides, and recovering it offers a direct path to faster kernels.

Doing so requires reasoning beyond cycle efficiency.
A kernel's actual execution time is jointly determined by (1) cycle count and (2) the chip's frequency over time.
These two quantities are fundamentally different.
Cycle count is dictated by the \emph{maximum} number of cycles across parallel compute and data-movement pipelines, but chip power demand and the resulting frequency over time are dictated by the \emph{sum} across all parallel pipeline activities at each moment in time.

\begin{figure}[t]
    \centering
    \begin{subfigure}[t]{0.436\linewidth}
        \centering
        \includegraphics[width=\linewidth]{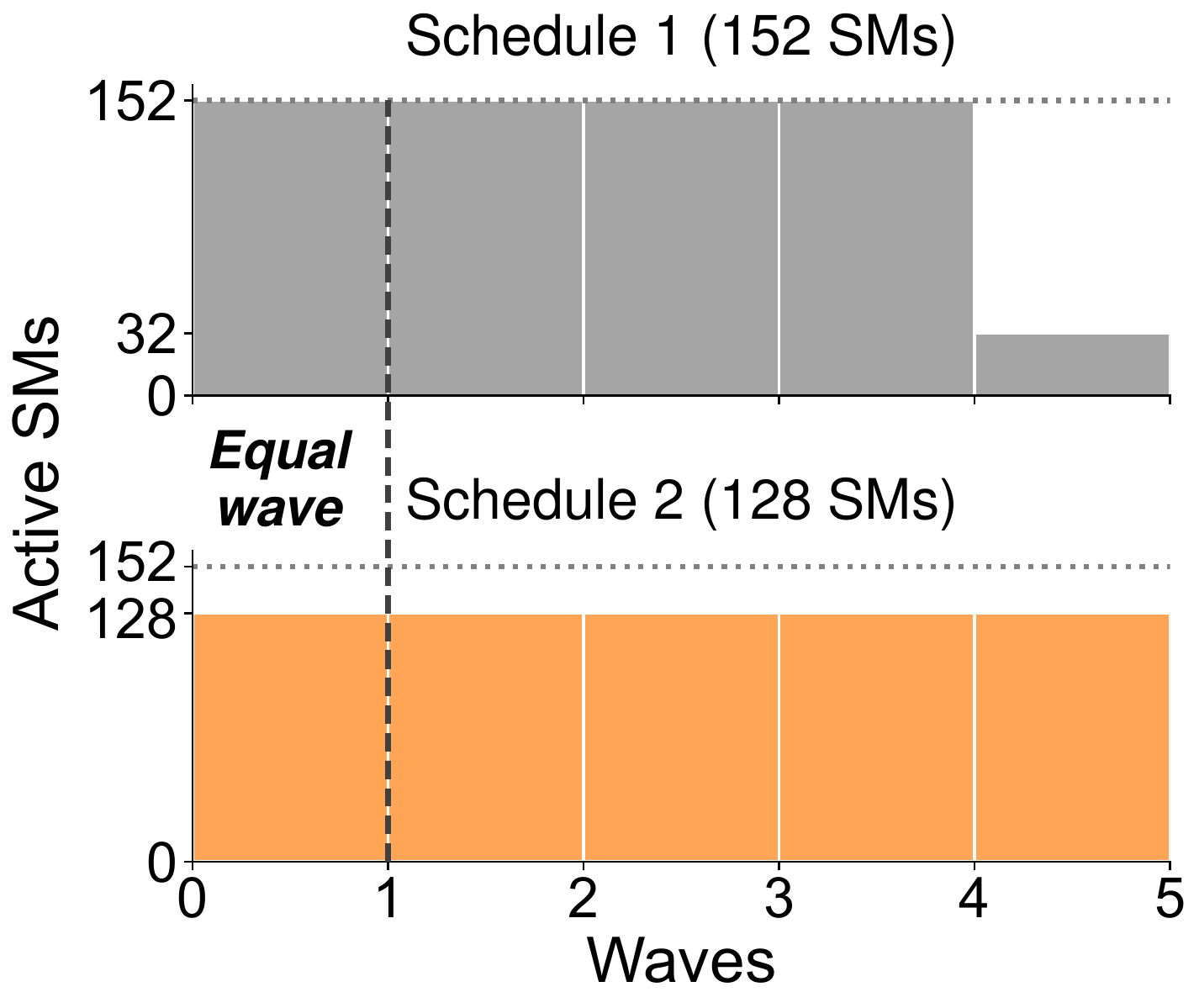}
        \caption{Cycle-centric view}
        \label{fig:tradeoff-timeline-cycles}
    \end{subfigure}%
    \hfill
    \begin{subfigure}[t]{0.543\linewidth}
        \centering
        \includegraphics[width=\linewidth]{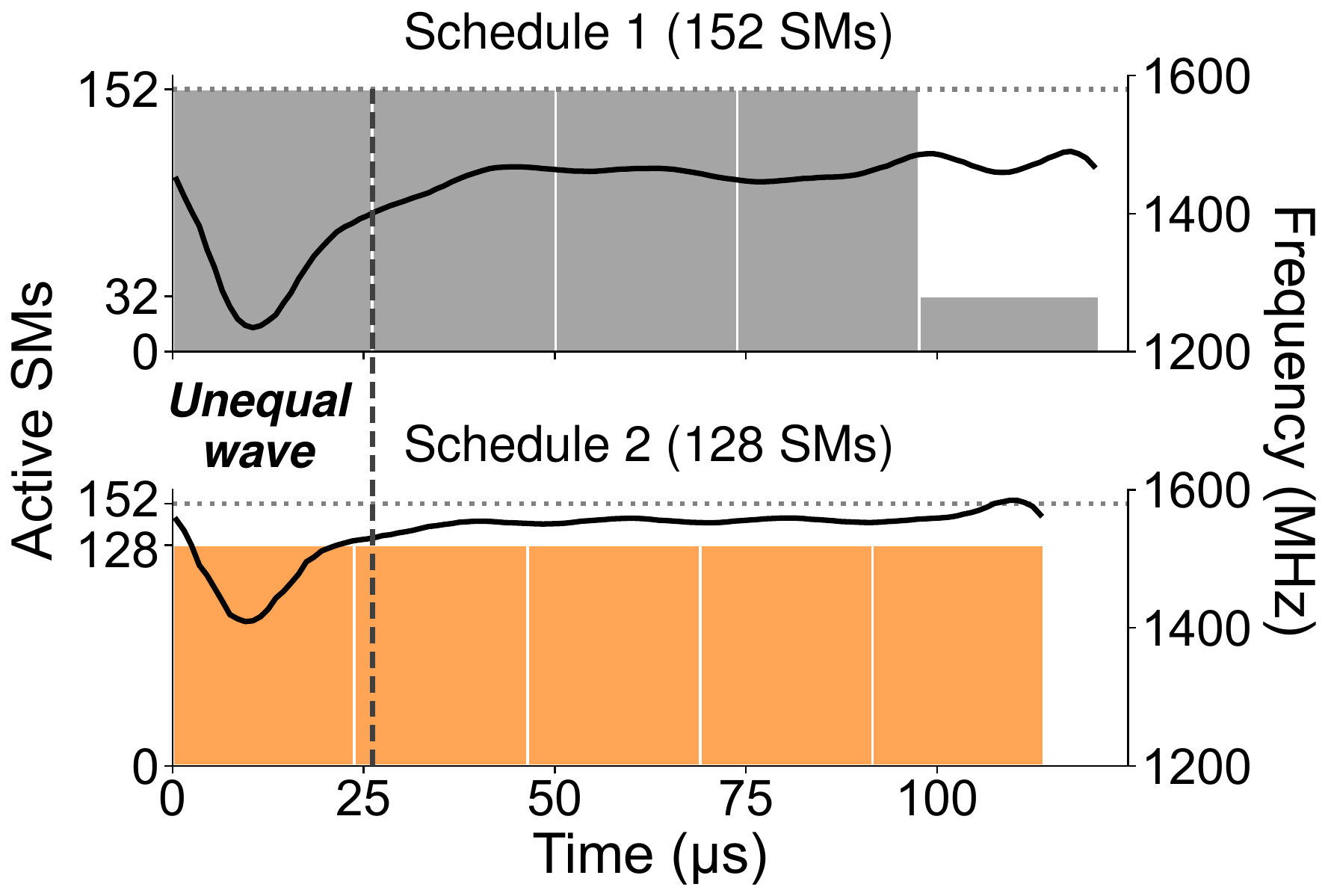}
        \caption{Actual execution}
        \label{fig:tradeoff-timeline-time}
    \end{subfigure}
    \caption{Comparison of Schedules~1 and~2 (Table~\ref{tab:tradeoff}) in (a)~cycle-centric view and (b)~actual execution time and operating frequency at TDP. Active SM count reflects instantaneous power demand.}
    \label{fig:tradeoff-timeline}
\end{figure}

\subsection{Guiding Principles for Kernel Optimization}
\label{sec:motivation-case-studies}

This \emph{max-versus-sum} asymmetry calls for a \emph{power-centric view} of kernel optimization.
Under power limits, maximizing performance means jointly accounting for cycle efficiency and power demand across all compute and memory pipelines.

To derive guiding principles for power-centric kernel optimization, we study two representative FP8 GEMMs ($C_{M\times N} = A_{M\times K} B_{K\times N}$) from Llama 3.1 70B~\cite{llama3-arxiv24} on an NVIDIA GB200 GPU and vary their kernel schedules.
Because data movement is hidden behind computation in a compute-bound GEMM, wave count dictates critical-path cycles, whereas compute and multi-tier memory traffic add up to determine power demand and sustained frequency.
For each schedule, we first profile it at a fixed frequency to measure cycle count (waves and \emph{iso-frequency time}) and power demand (HBM, cross-die, and L2 traffic, and \emph{iso-frequency power}).
We then run it normally at TDP to measure sustained frequency and execution time.\footnote{We measure traffic via Nsight Compute~\cite{ncu}, power via NVML~\cite{nvml}, and frequency via Nsight Systems~\cite{nsys}.}

\subsubsection{Cycle Count and Frequency Trade-Off}
\label{sec:motivation-tradeoff}

We first study an $A_{8192\times 8192}B_{8192\times 2560}$ GEMM (Table~\ref{tab:tradeoff}).
Starting from the fastest schedule in the CUTLASS~\cite{cutlass-github} search space (Schedule~1), we explore schedules outside that space: limiting active SMs (Schedule~2) and jointly tuning it with cluster shape (Schedules~3 and~4).

Schedule~1 uses all 152 SMs with a $2{\times}1$ cluster,\footnote{All case study schedules use two-thread-block $256{\times}256$ tiles.} running four full waves followed by a partial fifth wave.
In contrast, Schedule~2 uses only 128 SMs, spreading the same tiles evenly across five full waves.
In a cycle-centric view, both schedules are expected to execute in five waves (Figure~\ref{fig:tradeoff-timeline-cycles}) and take nearly the same iso-frequency time (Table~\ref{tab:tradeoff}), so using all 152 SMs appears at least as fast.

In actual execution, however, Schedule~2 finishes faster.
As shown in Figure~\ref{fig:tradeoff-timeline-time}, Schedule~1's frequency drops during its 152-SM waves, reflecting throttling from the high instantaneous power draw of running all SMs concurrently.
By limiting the number of active SMs to 128, Schedule~2 lowers peak power demand, sustains a higher frequency, and completes the five waves in less time.

Constraining the SM budget also interacts with cluster shape.
Schedule~3 keeps the 128-SM budget and enlarges the cluster to $2{\times}2$, which reduces L2 traffic through hardware multicast.\footnote{Multicast delivery has a small energy cost, which we model in \S\ref{sec:design-cost-model}.}
The lower memory power allows the GPU to sustain an even higher frequency, achieving the shortest execution time.
In contrast, applying the same $2{\times}2$ cluster to the maximum available 144 SMs\footnote{At most 144 SMs can be used concurrently with $2{\times}2$ clusters on GB200.}  (Schedule~4) hurts performance.
With 144 SMs, waves misalign with the matrix shape, reducing wave-to-wave locality and increasing HBM traffic.
The added memory power offsets the L2 traffic savings and lowers the sustained frequency.

Cycle-centric optimization misses these faster schedules.
By chasing maximum occupancy, it ignores the trade-off between cycle efficiency and sustained frequency, as well as how knobs like SM budget and cluster shape interact through power.
In fact, this trade-off extends beyond equal wave counts: even a schedule with more waves can finish faster when lower memory traffic enables a higher sustained frequency (\S\ref{sec:motivation-energycost}).

\principle{1}{Cycle count and sustained frequency can trade off.
Aggressively saturating the hardware may shorten the critical path, but it can raise power demand and throttle frequency enough to slow execution down.}

\subsubsection{Power as the Optimization Guide}
\label{sec:motivation-energycost}

Next we study how memory-tier energy costs drive average power demand and differentiate schedule performance on an $A_{8192\times 8192}B_{8192\times 14336}$ GEMM (Table~\ref{tab:tiebreaker}).
Starting from the same configuration as Schedule~1 (Schedule~5), we progressively cut memory traffic to raise sustained frequency.
Within the CUTLASS search space, we first reduce HBM and L2 traffic by tuning traversal order (Schedule~6) and cluster shape (Schedule~7).
Beyond it, we then override hardware thread-block dispatch to reduce cross-die traffic (Schedule~8), and finally push power savings until extra waves outweigh the frequency gain (Schedule~9).

Schedule~5 uses 152 SMs and a $2{\times}1$ cluster, traversing output tiles in row-major order (inner loop over $N$).
Because each row is long ($N{=}14336$), walking a full row loads many unique input tiles into L2 before they can be reused, leading to heavy HBM traffic, high power demand, and low sustained frequency.
Schedule~6 adopts 8-tile \emph{swizzling} (\texttt{s8}), traversing tiles in 2D groups of 8 tiles rather than one full row to improve L2 reuse (illustrated in Appendix~\ref{sec:appendix-swizzle}).
This reduces HBM traffic, lowers power demand, and sustains a higher frequency.
Schedule~7 further enlarges the cluster to $2{\times}2$ with 144 SMs, reducing L2 traffic through hardware multicast.
Although 144 SMs require one extra wave (25 waves), the lower power demand sustains a higher frequency and still finishes faster than Schedule~5.
Comparing Schedules~5 and~7, cycle count depends only on the number of waves because the kernel is compute-bound, whereas power demand sums the activity across all memory tiers running behind compute.
We show the per-pipeline breakdown in Appendix~\ref{sec:appendix-pipeline-breakdown}.

Schedules~5--7 still leave thread-block dispatch to the hardware scheduler, which spreads tiles across both compute dies.
As a result, both dies cache duplicate input tensors in their local L2 caches and fetch data across the cross-die link.
In contrast, Schedule~8 applies \emph{die partitioning} (\texttt{die}) along $M$, pinning each half of the output tiles to one die so each die caches only its own half of $A$---which fits comfortably in one die's L2.
Combined with column-major traversal, this schedule reduces HBM and cross-die traffic, sustaining a higher frequency and achieving the shortest execution time.
Finally, Schedule~9 combines die partitioning with a 128-SM $2{\times}2$ cluster.
Although it reaches the lowest power demand and highest frequency, the four extra waves (28 waves) outweigh the frequency gain, making it slower than Schedule~8.

In sum, when compute-bound schedules hide data movement behind compute cycles, the different energy costs of HBM, cross-die, and L2 traffic determine average power demand, sustained frequency, and actual execution time.
Because cycle-only models ignore this power signal, existing systems cannot distinguish these schedules without manual heuristics or on-device tuning~\cite{cutlass-github,deepgemm-github,flashattention4-mlsys26,flashinfer-mlsys25,tilelang-iclr26,triton-mapl19}.

\principle{2}{Power demand---beyond compute and memory utilization---should guide optimization.
Under power limits, neither compute nor memory reaches its hardware ceiling.
As a result, schedules with the same cycle count can still differ sharply in power draw, sustained frequency, and actual performance.}

%% file: sections/design.tex
\section{System Design}
\label{sec:design}

We now present \textsc{PinBeat}, a power-centric kernel execution system that minimizes wall-clock execution time based on the two guiding principles we have derived.
\textsc{PinBeat} separates execution into a \emph{static planning phase}, which analytically selects an execution plan, and a \emph{dynamic runtime phase}, which executes it on the target GPU.
We first present \textsc{PinBeat}'s system architecture (\S\ref{sec:design-overview}).
We then introduce its kernel execution abstraction and hardware profile (\S\ref{sec:design-repr}) and describe the analytical cycle--power cost model and planner (\S\ref{sec:design-model}).
Finally, we present the dynamic scheduling runtime (\S\ref{sec:design-runtime}) and discuss how the design generalizes beyond uniform, power-constrained workloads (\S\ref{sec:design-generalization}).

\begin{figure}[t]
    \centering
    \includegraphics[width=\linewidth]{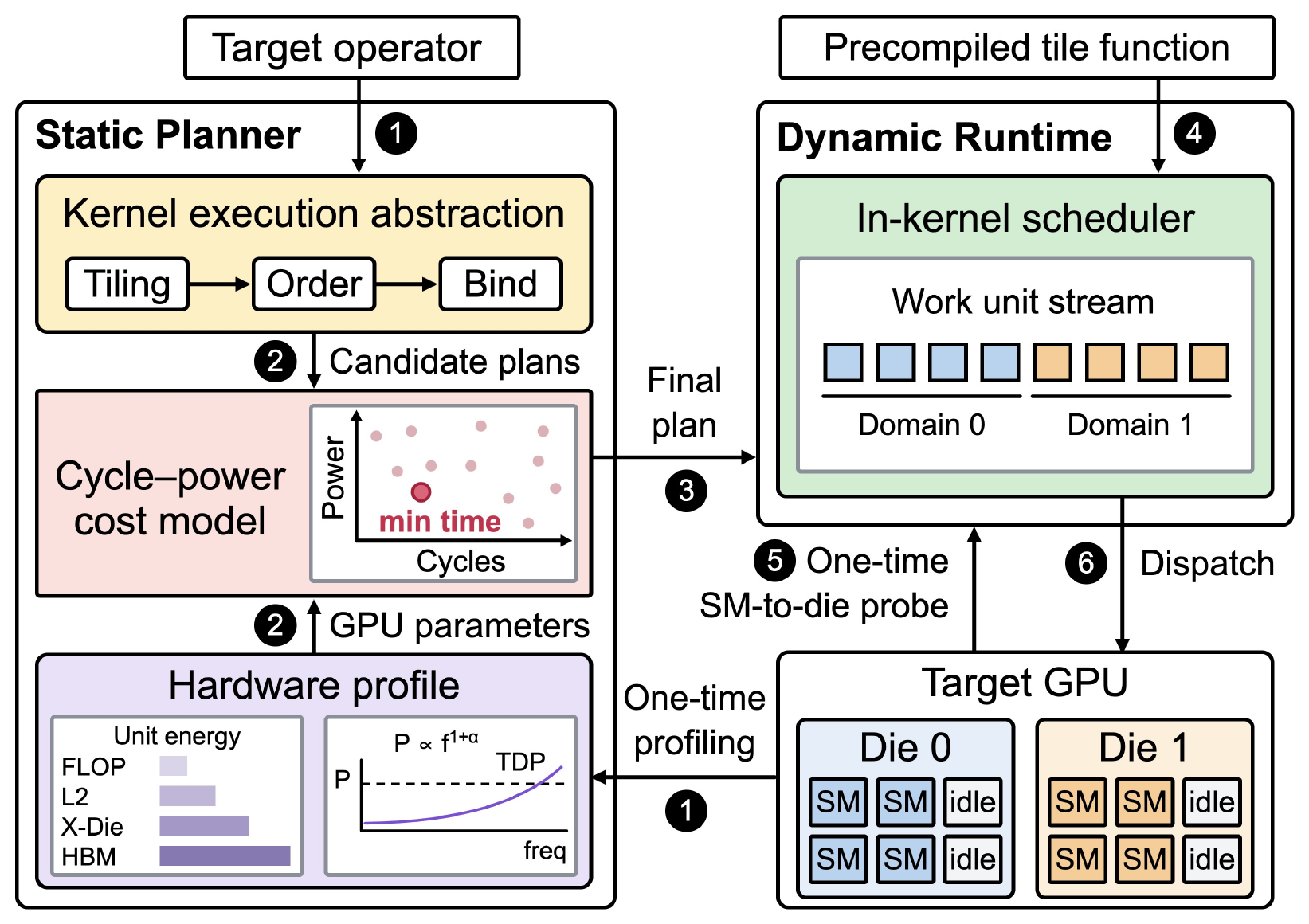}
    \vspace{-0.1in}
    \caption{\textsc{PinBeat} system architecture.}
    \label{fig:system-overview}
\end{figure}

\subsection{Overview}
\label{sec:design-overview}

Figure~\ref{fig:system-overview} illustrates \textsc{PinBeat}'s end-to-end workflow.
In the static planning phase, \blackcircled{1} \textsc{PinBeat} takes a tile-based operator and a one-time offline hardware profile.
\textsc{PinBeat}'s kernel execution abstraction decouples scheduling from per-tile computation, letting the planner uniformly generate candidate plans and derive their compute and memory activity across operators (\S\ref{sec:design-kernel-abs}).
On the other hand, the hardware profile isolates GPU architecture-specific parameters, keeping the planner portable across GPU generations (\S\ref{sec:design-hw-abs}).
\blackcircled{2} Together, they feed feasible plans and GPU parameters into an analytical cycle--power cost model (\S\ref{sec:design-model}).
Given these, \blackcircled{3} the cost model ranks each plan's wall-clock time from cycle count and power demand without running on the GPU and outputs the final execution plan with lowest estimated time.

\textsc{PinBeat} has a dynamic runtime (\S\ref{sec:design-runtime}) that executes the final plan on the target GPU.\@
It takes \blackcircled{3} the final plan, \blackcircled{4} a precompiled GPU function that computes \emph{one tile}, and \blackcircled{5} a one-time probe result of the target GPU's physical SM-to-die mapping at initialization time.\footnote{Due to manufacturing floorsweeping, the specific SM IDs that belong to each die vary across GPU instances of the same architecture.}
\blackcircled{6} The in-kernel scheduler dispatches tile computations in the order specified by the plan onto physical SMs belonging to the die intended by the plan.

\subsection{Planning Representation}
\label{sec:design-repr}

To plan kernel execution systematically across operators and GPU generations, \textsc{PinBeat} decouples kernel scheduling from both operator-specific computation and hardware-specific parameters.
This section defines the two inputs to the analytical planner (\S\ref{sec:design-model}).
The kernel execution abstraction expresses any tiled operator and its scheduling space (\S\ref{sec:design-kernel-abs}).
The hardware profile records the target GPU's parameters once offline (\S\ref{sec:design-hw-abs}).

\begin{figure*}[t]
    \centering
    \includegraphics[width=\textwidth]{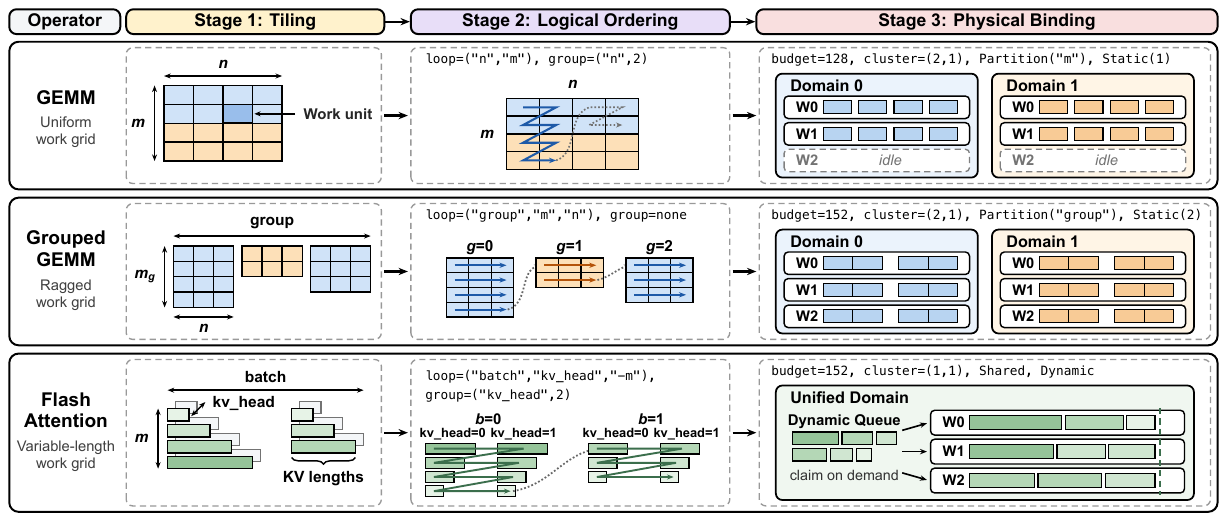}
    \vspace{-0.15in}
    \caption{
      Illustrative execution plans for GEMM, Grouped GEMM, and FlashAttention across \textsc{PinBeat}'s three stages:
      tiling (Stage~1), logical ordering (Stage~2), and physical binding (Stage~3).
      In Stage~3, \texttt{W0}--\texttt{W2} are persistent workers (grouped onto SMs by \texttt{cluster}), dashed \texttt{idle} workers are unused SMs under a reduced budget, and tile width reflects cycle cost.
    }
    \label{fig:schedule-examples}
\end{figure*}

\begin{figure}[t]
\begin{codebox}
\begin{lstlisting}[style=figcode]
class LogicalOrder {
  list<Dim> loop;           // Outer-to-inner traversal axes
  Dim group_dim; int group_size; // Tile swizzling
};
class PhysicalBinding {
  int        worker_budget; // Active workers
  Dim2       cluster_shape; // Cluster shape
  DomainBind domain_bind;   // Shared | Partition(dims)
  WorkerBind worker_bind;   // Static(chunk=B) | Dynamic
};
\end{lstlisting}
\end{codebox}
\caption{Schedule abstraction. \texttt{LogicalOrder} specifies how work units are traversed, and \texttt{PhysicalBinding} maps them onto domains, clusters, and workers.}
\label{fig:schedule-primitives}
\end{figure}

\subsubsection{Kernel Execution Abstraction}
\label{sec:design-kernel-abs}

GPU kernels for deep learning operators divide the output into tiles, where computing one output tile forms an atomic \emph{work unit}.
We observe that once an operator is decomposed into work units, each work unit's arithmetic and compute--memory overlap are self-contained.
As a result, a kernel's cycle count and multi-tier memory traffic depend only on three separable stages (the three columns of Figure~\ref{fig:schedule-examples}):
(1)~\emph{tiling}, which defines what each work unit computes and which input tensor slices it reads;
(2)~\emph{logical ordering}, which sets the execution order of work units over time; and
(3)~\emph{physical binding}, which places work units onto physical dies, clusters, and SMs.
Together, these three stages form an \emph{execution plan}, where only tiling is operator-specific and logical ordering plus physical binding form an operator-agnostic \emph{schedule}.
Unlike tile-based compilers~\cite{tvm-osdi18,triton-mapl19,tilelang-iclr26} that couple tiling and logical ordering at compile time, \textsc{PinBeat} extends scheduling to die-aware physical binding and interprets both logical ordering and physical binding dynamically at runtime (\S\ref{sec:design-runtime}).

\paragraph{Stage 1: Tiling.}
Tiling decomposes a target operator into a multi-dimensional grid of work units, one per output tile (Stage~1 of Figure~\ref{fig:schedule-examples}).
A \emph{tile configuration} specifies the output tile shape and the number of cooperating thread blocks that compute one work unit.
This choice fixes the intra-tile work for computing one output tile.
As a result, the tile configuration alone determines per-tile cycle efficiency.
Given the problem shape and tile configuration, the operator lowers into a grid of work units.
Each work unit records only its intrinsic properties: grid coordinate, compute volume, output writeback size, and the \emph{input tensor slices} it reads (\eg, row slice $A_m$ and column slice $B_n$ for GEMM tile $(m, n)$).
Compute volume can vary across work units, as in causal attention.
Each input tensor slice is described by a logical slice key and its size in bytes.
Work units that share a slice key reuse that slice in L2.
If they are placed in the same cluster, they can also share a single L2 read through hardware multicast.

\paragraph{Stage 2: Logical ordering.}
Logical ordering flattens the multi-dimensional grid of work units into a 1D logical stream, without referencing physical hardware.
It determines the temporal L2 reuse of input tensor slices across consecutive waves.
A \emph{logical order} (Figure~\ref{fig:schedule-primitives}) combines two knobs: \emph{traversal order} and \emph{tile swizzling}.
Traversal order sets the outer-to-inner traversal axes and may reverse an axis, deciding which input tensor slices stay resident in L2 across waves.
Tile swizzling walks work units in groups along an outer axis before advancing along the inner axis, allowing input tensor slices along both axes to be reused in L2.

\paragraph{Stage 3: Physical binding.}
Physical binding maps the logical stream of work units onto the GPU's physical hierarchy, which \textsc{PinBeat} models with three entities.
A \emph{domain} is an SM partition paired with its local L2 cache and HBM, covering both a single unified domain across the GPU and multiple domains aligned with physical compute dies.
A \emph{cluster} is a group of nearby SMs whose co-scheduled thread blocks can cooperate on a tile and share L2 reads via hardware multicast.
A \emph{worker} is a persistent execution unit---a single thread block or multiple cooperating thread blocks---that executes a sequence of work units.

A physical binding (Figure~\ref{fig:schedule-primitives}) configures four knobs.
\emph{Worker budget} sets the number of concurrently active workers, controlling wave count and wave uniformity.
\emph{Cluster shape} sets the cluster dimensions, controlling L2-read sharing while constraining the worker budget.
\emph{Domain binding} specifies whether the work-unit grid is dispatched to a single unified domain or split along selected axes across domains to reduce cross-die traffic.
Finally, \emph{worker binding} specifies how tiles are assigned to workers within a domain, statically assigning contiguous chunks of $B$ tiles in round-robin order or dynamically dispatching tiles to available workers on demand.

\paragraph{Expressiveness across operators.}
Figure~\ref{fig:schedule-examples} shows how composing tiling, logical ordering, and physical binding expresses diverse execution plans across operators.
For GEMM, the schedule pairs 2-tile swizzling with $M$-axis die partitioning across a 128-worker budget.
For Grouped GEMM, it adds an outer \texttt{group} axis, pins distinct experts to separate dies, and assigns 2-unit chunks to preserve intra-expert reuse within each worker.
For FlashAttention~\cite{flashattention4-mlsys26}, it reverses the query-tile axis to run heavy causal work units first, groups KV heads in pairs to reuse KV slices in L2, and uses dynamic binding to balance variable causal work across workers.

\subsubsection{Hardware Profile}
\label{sec:design-hw-abs}
\label{sec:design-char}

GPU generations vary in die layout, memory hierarchy, cluster support, and power management.
However, an analytical planner does not need a detailed hardware simulator to port across them.
\textsc{PinBeat} isolates GPU-specific parameters into a one-time offline \emph{hardware profile} with four groups needed by the planner (\S\ref{sec:design-model}):
\begin{denseenum}
  \item \textbf{Per-tile cycle efficiency} maps each candidate tile configuration to its per-cycle compute throughput, letting the planner convert a work unit's compute volume into cycles.
  \item \textbf{Topology and cache capacity} specify the number of compute dies, effective per-die L2 capacity, and supported cluster shapes with their maximum active SM counts.
  \item \textbf{Unit energy costs} record the dynamic energy per unit at a reference frequency for compute and each memory tier.
  \item \textbf{Power--frequency response} captures how steeply dynamic power scales with frequency and how strongly transient power spikes throttle the clock under power limits.
\end{denseenum}
Because all GPU-specific constants live in this profile, the cost model and planner port cleanly across GPU generations.
These parameters can be obtained by microbenchmarking, which we explain in Section~\ref{sec:impl}.

\subsection{Planner}
\label{sec:design-model}
Evaluating a combinatorial space of candidate execution plans on the GPU for each operator shape is impractical.
\textsc{PinBeat} instead performs planning on the host.
An analytical cost model scores each candidate (\S\ref{sec:design-cost-model}), and a planning policy prunes the search space to select the best plan (\S\ref{sec:design-planner}).
We first present the model for uniform-tile, power-constrained workloads which cover most deep learning operators, and generalize it to other workloads in Section~\ref{sec:design-generalization}.

\subsubsection{Cycle--Power Cost Model}
\label{sec:design-cost-model}
The cost model scores each candidate plan on the host by estimating its wall-clock time under a power limit.
We call it a cycle--power model because execution time depends on both how many cycles a plan takes and how much power it draws.
We first present the cost function, and then describe how \textsc{PinBeat} computes each major term.

\paragraph{Cost function definition.}
One way to estimate execution time would be to use a cycle-level hardware simulator~\cite{accelwattch-micro21} or a profiling-based instruction-level energy model~\cite{wattchmen-ics26} alongside a model of the GPU's power controller, but such approaches are costly or require on-device profiling.

Instead, \textsc{PinBeat} uses a closed form cost function that is designed to (1) strictly increase with execution time and (2) capture major contributors of execution time:
\begin{equation}
\mathrm{Cost}(S) = C(S)^{\alpha} \cdot E_{\mathrm{ref}}(S) \cdot \tau(S)
\label{eq:cost-objective}
\end{equation}
where $S$ is an execution plan and the major components are:
\begin{denseenum}
\item $C(S)$, the critical-path cycle count (more cycles increase execution time),
\item $E_{\mathrm{ref}}(S)$, the total dynamic energy\footnote{Power draw can be divided into static and dynamic components. Dynamic energy is an accumulation of dynamic power over execution time.} at the reference clock frequency (more energy lowers sustained frequency and increases execution time), and
\item $\tau(S)$, a power-spike correction factor (larger power spikes trigger deeper throttling and increase execution time).
\end{denseenum}
Finally, the scaling exponent $\alpha$ from the hardware profile captures how steeply dynamic power scales with frequency ($P_\mathrm{dynamic} \propto f^{1+\alpha}$; \S\ref{sec:design-hw-abs}), which varies across GPU generations.
For instance, a higher $\alpha$ means reducing energy yields smaller frequency gains, so minimizing cycles matters more and $C(S)$ receives greater weight.
Appendix~\ref{sec:appendix-objective} shows that this cost function strictly increases with execution time.

\paragraph{Critical-path cycle count.}
Workers execute tiles in waves, so critical-path cycles equal the busiest domain's wave count times the cycles per tile:
\begin{equation}
C(S) = \max_{d} \left\lceil \frac{T_d}{W_d} \right\rceil \cdot \frac{\mathrm{FLOPs}_{\mathrm{tile}}}{\mathrm{Throughput}(t)}
\label{eq:cost-cycles}
\end{equation}
where $T_d$ and $W_d$ are domain $d$'s assigned work units and active workers, and $\mathrm{Throughput}(t)$ is tile configuration $t$'s per-cycle throughput from the hardware profile (\S\ref{sec:design-hw-abs}).

\paragraph{Total dynamic energy.}
We sum work volumes $B_\ell(S)$ across compute and memory tiers $\mathcal{L}$, weighted by unit energy costs $e_\ell$ from the hardware profile (\S\ref{sec:design-hw-abs}):
\begin{equation}
E_{\mathrm{ref}}(S) = \sum_{\ell \in \mathcal{L}} B_\ell(S) \cdot e_\ell
\label{eq:cost-energy}
\end{equation}
Compute, shared-memory accesses, and output writebacks are fixed by the work units.
For the four schedule-dependent memory tiers, a \emph{multi-domain traffic model} estimates their volumes in $O(1)$ closed form for uniform grids (full formulation in Appendix~\ref{sec:appendix-traffic}).
Local L2 reads and cluster multicast copies follow directly from the tile configuration (per-unit slice reads) and cluster shape (multicast factor).
Cross-die and HBM traffic depend on L2 misses.
Because waves repeat regularly, we avoid costly tile-by-tile L2 simulation and compute how much data enters each domain's L2 between consecutive reuses of a slice.
If that volume exceeds L2 capacity, the slice is evicted and refetched from HBM, adding a cross-die transfer when it resides on another die.

\paragraph{Power-spike correction factor.}
An uneven plan with a partial tail wave packs more active workers into earlier full waves, raising peak power and triggering stronger throttling (\S\ref{sec:motivation-tradeoff}).
We model this penalty via \emph{wave occupation} $\rho(S) \in (0, 1]$, the ratio of work units to worker-wave slots:
\begin{equation}
\tau(S) = 1 - \lambda + \frac{\lambda}{\rho(S)}
\label{eq:cost-penalty}
\end{equation}
where $\lambda \in [0, 1]$ from the hardware profile (\S\ref{sec:design-hw-abs}) captures how strongly the target GPU throttles under transient power spikes ($\lambda = 0$ means no sensitivity).
Full waves ($\rho(S) = 1$) incur no penalty ($\tau(S) = 1$), whereas partial tail waves ($\rho(S) < 1$) increase $\tau(S)$.

\begin{algorithm}[t]
  \caption{Joint cycle--power planning algorithm}
  \label{alg:planning-policy}
  \small
  \SetArgSty{textnormal}
  \KwIn{Target operator $\mathcal{O}$, hardware profile $\mathcal{H}$}
  \KwOut{Selected execution plan $S^*$}
  $\mathcal{E} \gets \emptyset$, $c^* \gets \infty$\;
  \ForEach{tile configuration $t$ valid for $(\mathcal{O}, \mathcal{H})$}{
    Lower $(\mathcal{O}, t)$ into work-unit grid $\mathcal{W}$\;
    \ForEach{valid physical binding $b$ under $\mathcal{H}$}{
      \lIf{cost lower bound of $(t, b) > (1 + \epsilon)\,c^*$}{\textbf{continue}}
      \ForEach{unique logical order $\pi$ for $\mathcal{W}$}{
        Compute cycles $C$ \Comment*[r]{Eq.~\ref{eq:cost-cycles}}
        Estimate tier traffic $\{B_\ell\}$ via traffic model\;
        $E_{\mathrm{ref}} \gets \sum_{\ell \in \mathcal{L}} B_\ell \cdot e_\ell$ \Comment*[r]{Eq.~\ref{eq:cost-energy}}
        Compute $\rho$; $\tau \gets 1 - \lambda + \lambda / \rho$ \Comment*[r]{Eq.~\ref{eq:cost-penalty}}
        $\mathrm{cost} \gets C^{\alpha} \cdot E_{\mathrm{ref}} \cdot \tau$ \Comment*[r]{Eq.~\ref{eq:cost-objective}}
        $c^* \gets \min(c^*, \mathrm{cost})$\;
        $\mathcal{E} \gets \mathcal{E} \cup \{(t, \pi, b, \mathrm{cost})\}$\;
      }
    }
  }
  Select lowest-cost plan $S^*$ in $\mathcal{E}$, breaking $\epsilon$-ties by L2 reuse\;
  \Return{$S^*$}\;
\end{algorithm}

\subsubsection{Planning Policy}
\label{sec:design-planner}

Building on the cost model, \textsc{PinBeat}'s planning policy (Algorithm~\ref{alg:planning-policy}) searches the joint space of tile configurations, logical orders, and physical bindings to identify the best execution plan.
Because naively scoring every candidate can incur high planning overhead, \textsc{PinBeat} uses pruned search to find the lowest-cost plan efficiently.
Given a target operator and hardware profile, the planner lowers each valid tile configuration into a work-unit grid and enumerates feasible logical orders and physical bindings under hardware constraints.
After deduplicating identical work-unit sequences, it scores each candidate with the cycle--power objective (Equation~\ref{eq:cost-objective}).

To keep search fast without losing optimality, the planner prunes any tile-configuration and physical-binding pair whose cost lower bound---computed from minimum critical-path cycles and unavoidable memory traffic---exceeds the best cost found so far by more than a narrow relative tie band ($\epsilon$).
Because this bound never overestimates, pruning returns the exact same plan as exhaustive scoring.
When multiple plans fall within $\epsilon$ of the lowest cost, the planner breaks ties by favoring higher input-slice sharing across concurrent work units and shorter peak L2 reuse distance.
Overall, this policy searches the full plan space in tens to hundreds of milliseconds on the CPU (\S\ref{sec:eval-model}), enabling zero-tuning deployment.

\subsection{Dynamic Scheduling Runtime}
\label{sec:design-runtime}

Embedding schedules into compiled kernels incurs per-schedule recompilation overhead, and physical SM-to-die mappings vary across GPU instances and are unknown at compile time.
Our insight is to decouple scheduling from kernel compilation and interpret the schedule dynamically at runtime.
Because computing one output tile depends only on its tile configuration and coordinates, each operator's tile function is compiled once and reused.
At runtime, an operator-agnostic in-kernel scheduler decides which tile runs next and passes its coordinates to the precompiled tile function.

To realize this design, \textsc{PinBeat} lowers the chosen schedule into a compact \emph{schedule descriptor} that encodes each domain's ordered work-unit stream.
At initialization, the runtime probes the GPU's physical SM-to-die layout and translates the global worker budget into per-domain budgets (\S\ref{sec:impl}).
It then launches persistent workers that interpret the descriptor in four steps (Figure~\ref{fig:in-kernel-scheduler}).
First, \codehl{stageBinding}{\texttt{Identify}} queries each worker's physical SM ID to determine its domain and local rank, exiting immediately if that domain's worker budget is full.
Second, in each iteration, \codehl{stageBinding}{\texttt{Dispatch}} acquires the next position in the domain's stream, advancing by strided chunks under static binding or claiming the next unassigned position under dynamic binding.
Third, \codehl{stageOrdering}{\texttt{Order}} resolves that position into a logical work unit using the schedule descriptor (\S\ref{sec:impl}).
Finally, \codehl{stageTiling}{\texttt{ComputeTile}} decodes the work unit's multi-dimensional coordinates and invokes the precompiled tile function.

\begin{figure}[t]
\begin{codebox}
\begin{lstlisting}[style=figcode, escapeinside={(*}{*)}]
(domain, rank) = (*\codehl{stageBinding}{Identify}*)(desc);   // Once at kernel entry
if (rank >= worker_budget[domain]) return;
for (k = 0; ; k++) {
  pos = (*\codehl{stageBinding}{Dispatch}*)(desc, domain, rank, k); // Next position
  tile = (*\codehl{stageOrdering}{Order}*)(desc, domain, pos);
  if (tile == END) break;
  (*\codehl{stageTiling}{ComputeTile}*)(Coords(tile));
}
\end{lstlisting}
\end{codebox}
\caption{Dynamic in-kernel tile scheduler. Each worker runs the schedule descriptor (\texttt{desc}), handling \codehl{stageBinding}{physical binding}, \codehl{stageOrdering}{logical ordering}, and the \codehl{stageTiling}{tile function}.}
\label{fig:in-kernel-scheduler}
\end{figure}

\subsection{Generalization}
\label{sec:design-generalization}

\paragraph{Non-uniform workloads.}
While Section~\ref{sec:design-model} assumes uniform work units across a single dense grid, complex operators introduce non-uniformity across groups (\eg, Grouped GEMM) or across individual work units (\eg, causal FlashAttention).
Our cost model extends naturally to both without changing the cycle--power objective.
When work-unit durations vary, critical-path cycles become the total cycles of the busiest worker, and wave occupation becomes the ratio of useful work-unit cycles to total allocated worker cycles.
The multi-domain traffic model applies the same L2-capacity check at a finer granularity (Appendix~\ref{sec:appendix-traffic}).
For ragged workloads, it sums traffic across per-group sub-grids; when work-unit costs vary, it counts the data concurrent workers load into L2 over the time interval between consecutive accesses to a shared slice rather than across uniform waves.

\paragraph{Non-power-constrained workloads.}
Some workloads, such as attention decoding or small-shape kernels, run below the GPU power limit because they are memory- or latency-bound rather than compute-saturated.
Without power throttling, the GPU stays near its maximum clock frequency, so \textsc{PinBeat}'s objective reduces to minimizing critical-path cycles.
Profiled per-cycle throughput still captures intra-tile efficiency.
Meanwhile, \textsc{PinBeat}'s schedule abstraction and traffic model remain valuable: schedules such as die partitioning reduce L2 misses and cross-die traffic, cutting memory latency and bandwidth pressure to lower execution cycles.

%% file: sections/implementation.tex
\section{Implementation}
\label{sec:impl}
We implement \textsc{PinBeat} in $14$K lines of Python and C++/CUDA with a \texttt{plan()} and \texttt{run()} interface for static planning and dynamic execution.
The CPU planner (\S\ref{sec:design-repr}--\S\ref{sec:design-model}) runs in Python, offloading candidate scoring to multi-threaded, batched C++ extensions.
The in-kernel scheduler (\S\ref{sec:design-runtime}) is a C++/CUDA and CuTe DSL library that plugs directly into CUTLASS~\cite{cutlass-github}, FlashAttention-4~\cite{flashattention4-mlsys26}, and FlashInfer~\cite{flashinfer-mlsys25} tile functions.
We used AI coding agents to assist with implementation and evaluation, with all code and results verified by the authors.

To implement the dynamic runtime (\S\ref{sec:design-runtime}), the one-time initialization probe measures each SM's access latency to a fixed memory address and groups SMs with matching latencies by die.
For die-partitioned schedules, we balance tile work and worker budgets across domains in proportion to each die's SM count.
Rather than relying on CUDA Green Contexts~\cite{cuda-green-contexts} for die partitioning, \textsc{PinBeat} enforces it directly inside the kernel without extra runtime overhead.
The schedule descriptor is passed as a compact kernel-argument struct for uniform-tile workloads and stored as a global-memory lookup table for non-uniform workloads.
Each lookup reads only a few integers per work unit, a negligible overhead.
Within \texttt{Dispatch}, static binding advances via strided offset arithmetic, while dynamic binding claims tiles through hardware Cluster Launch Control~\cite{blackwell-arch} or an atomic queue counter.

To build each GPU's hardware profile (\S\ref{sec:design-char}), we use an automated offline microbenchmark suite (Appendix~\ref{sec:appendix-characterization}).
CUDA microbenchmarks stress compute and each memory tier at a reference clock,\footnote{Reference frequency: $1200$\,MHz on GB200, $1500$\,MHz on Rubin.} subtracting idle power from NVML~\cite{nvml} steady-state power to measure unit dynamic energy.
We find effective per-die L2 capacity by sweeping buffer sizes under NCU~\cite{ncu} until L2 misses appear.
Finally, we fit the throttling parameters ($\alpha, \lambda$) by running a reference GEMM across full and partial waves, regressing locked-clock energy against execution time under TDP.

%% file: sections/evaluation.tex
\section{Evaluation}
\label{sec:eval}

We evaluate \textsc{PinBeat} on seven operator types across five models and two recent GPU architectures against state-of-the-art libraries and compilers.
Our key findings are as follows:
\begin{denseitemize}
  \item On NVIDIA GB200 and Rubin GPUs, \textsc{PinBeat} outperforms state-of-the-art baselines by $1.21\times$ on average (up to $3.87\times$) on power-constrained operators, and by $1.72\times$ on average (up to $5.55\times$) on non-power-constrained operators (\S\ref{sec:eval-gb200}--\ref{sec:eval-rubin}).
  \item \textsc{PinBeat} kernels improve vLLM end-to-end prefill latency by $1.17\times$ on average (up to $1.42\times$) (\S\ref{sec:eval-e2e}).
    \item \textsc{PinBeat}'s analytical planner selects plans within 2\% of the optimum on average in under a second on the CPU, replacing hours of GPU tuning (\S\ref{sec:eval-model}).
\end{denseitemize}

\subsection{Experimental Setup}
\label{sec:eval-setup}

\paragraph{Testbed.}
We evaluate \textsc{PinBeat} on two GPU architectures: NVIDIA GB200 GPU (NVL72, 1,200\,W TDP, dual-die) and an NVIDIA Rubin GPU (VR NVL72, 2,300\,W TDP, dual-die).
Both platforms run on CUDA 13.4 and PyTorch 2.14.

\paragraph{Metric.}
We measure operator (kernel) and end-to-end latency (e.g., vLLM prefill) directly on hardware and report \textsc{PinBeat}'s speedup relative to each baseline.
We take the geometric mean of speedups when reporting averages.

\paragraph{Workloads.}
We must select (1) representative operators to evaluate and (2) input shapes to invoke them with.
We first select four LLMs that cover important architectural dimensions: Llama3.1-8B~\cite{llama3-arxiv24} (dense LLM), Qwen3.8-27B~\cite{qwen38-hf26} (dense LLM with Gated DeltaNet or GDN), Qwen3.6-35B-A3B~\cite{qwen36-hf26} (MoE with GDN), and Nemotron3.5-74B-A9B~\cite{nemotron35-bolt-report26} (MoE with Mamba-2).
From these models, we evaluate six dominant operators: GEMM, grouped GEMM, prefill attention, decode attention, Gated DeltaNet, and Mamba-2 SSD.
For GEMM, prefill \& linear attention, and end-to-end LLM runs, we evaluate on single-request prompts of 2,048 and 8,192 tokens, as well as three multi-request, variable-length prefix-caching batches derived from AgentX traces~\cite{agentx-semianalysis26}.
For grouped GEMM and end-to-end Mixture-of-Experts runs, we drive expert routing with real prompts from LMSYS-Chat-1M~\cite{lmsyschat-iclr24}, alongside synthetic uniform and skewed routing at the operator level.
For decode attention, we evaluate across batch sizes 1, 8, and 64 with context lengths of 2,048 and 8,192.
Following standard practice, GEMM and grouped GEMM run in FP8, while all attention variants run in BF16.
We also evaluate ResNet-50~\cite{resnet-cvpr16} convolutions in Appendix~\ref{sec:appendix-conv}.

\paragraph{Baselines.}
Operator performance of \textsc{PinBeat} kernels is compared against three classes of baselines:
\begin{denseitemize}
  \item \textbf{Vendor libraries:} cuBLAS 13.8.0~\cite{cublas-docs}, cuDNN 9.26.0~\cite{cudnn-arxiv14}
  \item \textbf{Open-source kernel libraries:}\footnote{At the time of evaluation, CUTLASS and DeepGEMM do not have Rubin-specific kernel tuning heuristics, so we apply GB200 heuristics.} CUTLASS 4.8.0~\cite{cutlass-github} in vLLM~\cite{vllm-github}, DeepGEMM 2.8.2~\cite{deepgemm-github}, FlashAttention-4 (FA4) v4.0.0.beta34~\cite{flashattention4-mlsys26}, and FlashInfer 0.7.0.post1~\cite{flashinfer-mlsys25}
  \item \textbf{Autotuning compilers:} Triton 3.8.0~\cite{triton-mapl19}, TileLang 0.1.15~\cite{tilelang-iclr26,pipethreader-osdi25} (official or in vLLM, whichever is better)
\end{denseitemize}
For end-to-end evaluation, we integrate \textsc{PinBeat} kernels into vLLM 0.31.0 and compare against stock vLLM on GB200.
Because vLLM's support for most of our evaluated models on Rubin is still immature, we report end-to-end Llama3.1-8B results on Rubin in Appendix~\ref{sec:appendix-rubin-e2e}.

\begin{table}[t]
    \centering
    \scriptsize
    \setlength{\tabcolsep}{1.1pt}
    \renewcommand{\arraystretch}{1.15}
    \caption{Representative subset of operator configurations. BS: number of requests; $E$: total experts; $k$: active experts per token; $Q$: query length; $KV$: total context length with prefix and query.}
    \label{tab:eval-operator-shapes}
    \begin{tabular}{@{}llll@{}}
        \toprule
        \textbf{Operator} & \textbf{Configuration} & \textbf{Model} & \textbf{Label} \\
        \midrule
        GEMM & $M{=}2048, N{=}28672, K{=}4096$ & Llama3.1-8B & \texttt{M2} \\
        GEMM & $M{=}2048, N{=}5120, K{=}17408$ & Qwen3.8-27B & \texttt{M6} \\
        GEMM & $M{=}8192, N{=}2048, K{=}512$ & Qwen3.6-35B-A3B & \texttt{M12} \\
        GEMM & $M{=}8192, N{=}4096, K{=}8192$ & Nemotron3.5-74B-A9B & \texttt{M16} \\
        \midrule
        Grouped GEMM & $E{=}256, k{=}8$, Q${=}8192$, real & Qwen3.6-35B-A3B & \texttt{G3} \\
        Grouped GEMM & $E{=}496, k{=}9$, Q${=}2048$, uniform & Nemotron3.5-74B-A9B & \texttt{G10} \\
        Grouped GEMM & $E{=}240, k{=}9$, Q${=}8192$, skewed & Nemotron3.5-74B-A9B & \texttt{G15} \\
        \midrule
        Prefill attn. & BS${=}1, Q{=}2048, KV{=}2048$ & Llama3.1-8B & \texttt{A1} \\
        Prefill attn. & BS${=}1, Q{=}8192, KV{=}46553$ & Qwen3.8-27B & \texttt{A8} \\
        Prefill attn. & BS${=}8, Q{=}137\text{--}2112, KV{=}31\text{--}228\text{K}$ & Nemotron3.5-74B-A9B & \texttt{A20} \\
        \midrule
        Decode attn. & BS${=}1, KV{=}8192$ & Llama3.1-8B & \texttt{D1} \\
        Decode attn. & BS${=}8, KV{=}2048$ & Qwen3.8-27B & \texttt{D5} \\
        Decode attn. & BS${=}64, KV{=}8192$ & Nemotron3.5-74B-A9B & \texttt{D12} \\
        \midrule
        Gated DeltaNet & BS${=}1, Q{=}2048, KV{=}2048$ & Qwen3.8-27B & \texttt{L1} \\
        Gated DeltaNet & BS${=}1, Q{=}8192, KV{=}8192$ & Qwen3.6-35B-A3B & \texttt{L4} \\
        Mamba-2 SSD & BS${=}1, Q{=}8192, KV{=}8192$ & Nemotron3.5-74B-A9B & \texttt{L6} \\
        \bottomrule
    \end{tabular}
\end{table}

\subsection{Operator Performance on NVIDIA GB200}
\label{sec:eval-gb200}

\begin{figure*}[t]
    \centering
    \includegraphics[width=0.79\textwidth]{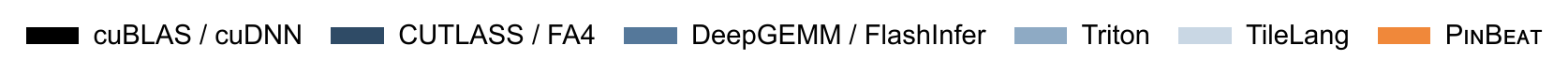}\\[-6pt]
    \includegraphics[width=0.89\textwidth]{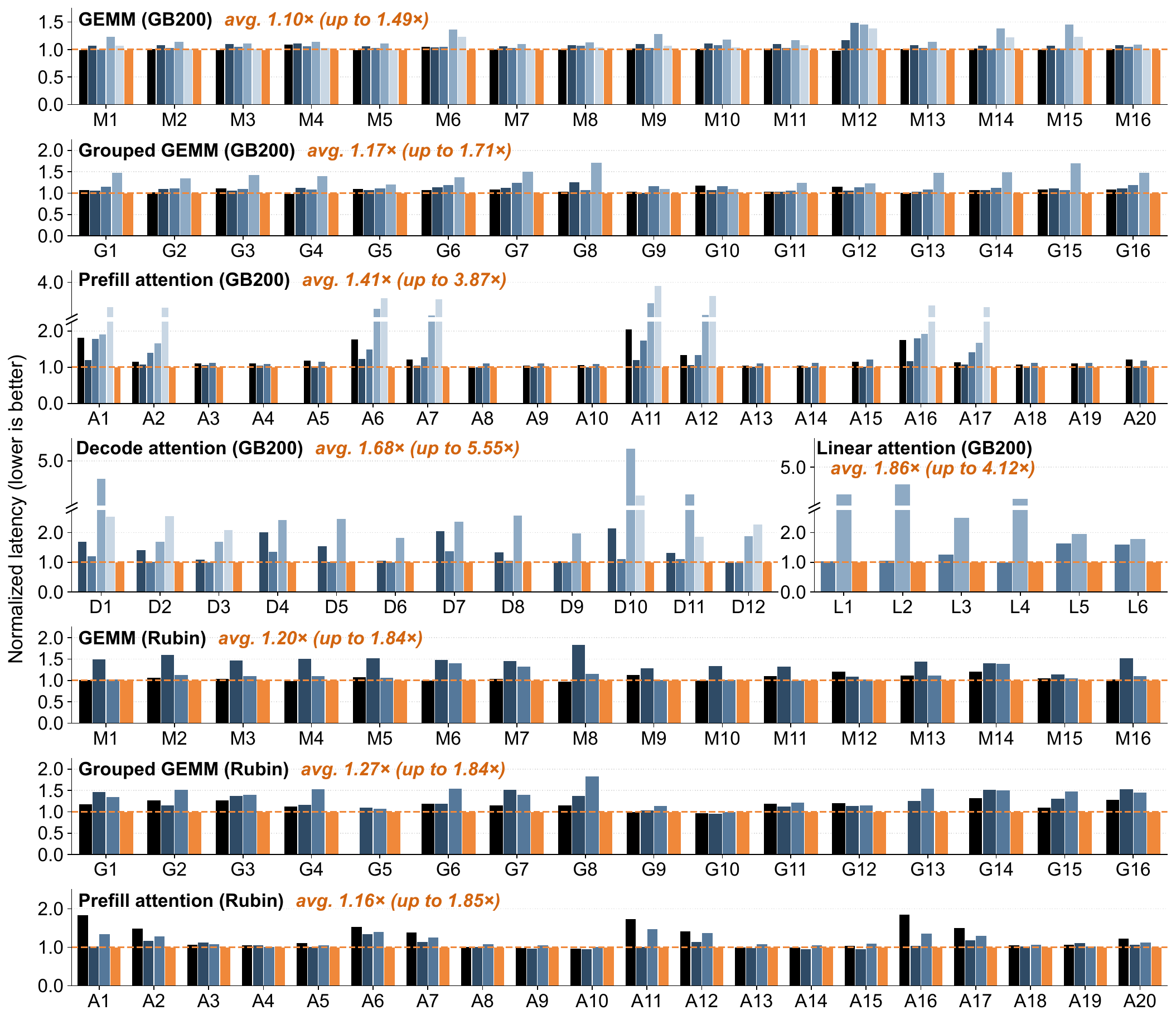}
    \caption{Normalized operator latency relative to \textsc{PinBeat} (lower is better).
    Rows~1--4 show GB200 and Rows~5--7 show Rubin; all rows share the top legend.
    cuBLAS, CUTLASS, and DeepGEMM apply to GEMM and grouped GEMM, whereas cuDNN, FA4, and FlashInfer apply to attention variants.
    Missing bars indicate unsupported or failed runs.}
    \label{fig:eval-operators}
\end{figure*}

Figure~\ref{fig:eval-operators} compares \textsc{PinBeat} against all baselines across GEMM, grouped GEMM, prefill attention, decode attention, and linear attention.
Table~\ref{tab:eval-operator-shapes} lists a representative subset of evaluated shapes, with the full set in Appendix~\ref{sec:appendix-shapes}.

\paragraph{GEMM (row 1) and grouped GEMM (row 2).}
On GB200, \textsc{PinBeat} outperforms all vendor, open-source, and autotuning baselines on GEMM and grouped GEMM.
It achieves average speedups of $1.05\times$ over cuBLAS (up to $1.18\times$), $1.09\times$ over CUTLASS (up to $1.26\times$), $1.10\times$ over DeepGEMM (up to $1.49\times$), and $1.30\times$ over Triton (up to $1.71\times$), as well as $1.09\times$ over TileLang on GEMM (up to $1.39\times$).
Unlike CUTLASS and DeepGEMM, which rely on manual heuristics; or Triton and TileLang, which require on-device autotuning, \textsc{PinBeat} selects these plans analytically with zero on-device tuning.

These gains come from jointly optimizing tile configuration, logical ordering, and physical binding under our cycle--power objective.
For GEMM, \textsc{PinBeat} lowers the active SM budget on $25\%$ of shapes to avoid power spikes that throttle frequency.
It also partitions work across dies on $50\%$ of shapes, where large working sets benefit from local L2 caching.
Grouped GEMM benefits even more from die partitioning, which \textsc{PinBeat} selects on all shapes.
This is because routed experts form independent GEMM subproblems, and pinning whole experts to individual dies keeps each expert's weights in a single die's L2, avoiding duplicate caching and reducing cross-die traffic.

\paragraph{Prefill attention (row 3).}
Across all 20 fixed-length and variable-length prefix workloads on GB200, \textsc{PinBeat} achieves average speedups of $1.25\times$ over cuDNN (up to $2.06\times$), $1.07\times$ over FA4 (up to $1.23\times$), and $1.28\times$ over FlashInfer (up to $1.80\times$).
On the eight non-prefix shapes supported by Triton and TileLang, \textsc{PinBeat} is $2.23\times$ faster than Triton (up to $3.12\times$) and $3.20\times$ faster than TileLang (up to $3.87\times$).

As in GEMM, the best schedule shifts with workload size and L2 pressure.
On shorter contexts such as Llama3.1-8B at 2,048 tokens (\texttt{A1}), the KV cache fits in L2.
\textsc{PinBeat} therefore optimizes for cycle efficiency, reversing the query axis to run the longest causal tiles first under dynamic worker binding.
On longer contexts such as Qwen3.8-27B at 8,192 tokens (\texttt{A7}), greedy query-first traversal thrashes L2 across KV heads.
Here, \textsc{PinBeat} groups KV heads in pairs and reverses query tiles within each group to reuse KV slices in L2.
Although this adds slight cycle overhead, lower memory power sustains a higher clock frequency and reduces actual latency.
When multi-request prefix caches exceed one die's L2 capacity---such as Qwen3.8-27B with eight AgentX requests (\texttt{A10})---\textsc{PinBeat} partitions batch and KV-head streams across dies to localize KV accesses and cut cross-die traffic.

\paragraph{Decode attention and linear attention (row 4).}
\textsc{PinBeat} also generalizes to memory- or latency-bound, non-power-constrained workloads (\S\ref{sec:design-generalization}): decode attention and linear attention operators (GDN and Mamba-2 SSD).
It achieves average speedups of $1.15\times$ over FlashInfer (up to $1.65\times$) and $2.59\times$ over Triton (up to $5.55\times$), plus $1.44\times$ over FA4 (up to $2.16\times$) and $2.42\times$ over TileLang (up to $3.45\times$) on decode attention.
When workloads run below the power limit, \textsc{PinBeat} naturally reduces to minimizing memory-tier traffic and critical-path cycles, still benefiting from tile granularity, logical ordering, and die-aware physical binding.

\subsection{Operator Performance on NVIDIA Rubin}
\label{sec:eval-rubin}

NVIDIA Rubin is an emerging GPU architecture with a dual-die layout and a similar tile candidate space to GB200.
For Rubin, we focus on our main power-constrained operators: GEMM, grouped GEMM, and prefill attention.

As Figure~\ref{fig:eval-operators} (rows 5--7) shows, \textsc{PinBeat} continues to outperform baselines on Rubin.
For GEMM and grouped GEMM, \textsc{PinBeat} achieves average speedups of $1.12\times$ over native cuBLAS (up to $1.32\times$), and outperforms the ported GB200 heuristics of CUTLASS and DeepGEMM by $1.34\times$ (up to $1.84\times$) and $1.24\times$ (up to $1.84\times$), respectively.
Across the 20 prefill attention workloads, \textsc{PinBeat} similarly achieves average speedups of $1.24\times$ over cuDNN (up to $1.85\times$), $1.07\times$ over FA4 (up to $1.35\times$), and $1.17\times$ over FlashInfer (up to $1.48\times$).
Even though Rubin shares a dual-die layout and tile candidate space with GB200, its different memory-tier energy costs and power--frequency response cause GB200-tuned heuristics to transfer poorly, while vendor libraries require substantial manual effort to tune for a new GPU generation.
In contrast, \textsc{PinBeat} automatically derives hardware-adapted plans by capturing hardware characteristics via one-time offline profiling (\S\ref{sec:design-hw-abs}).

\subsection{End-to-End Performance on NVIDIA GB200}
\label{sec:eval-e2e}

\begin{figure*}[t]
    \centering
    \includegraphics[width=0.90\textwidth]{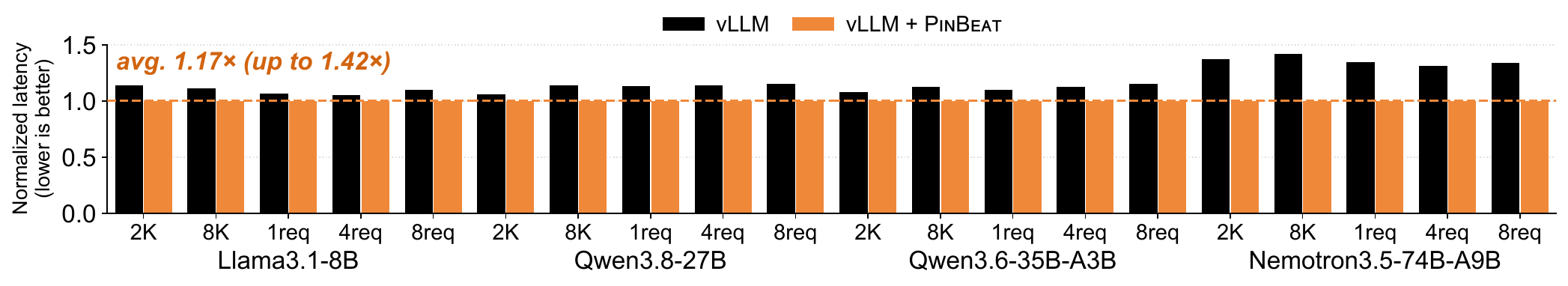}
    \caption{Normalized end-to-end prefill latency of vLLM and \textsc{PinBeat} (lower is better).}
    \label{fig:eval-e2e}
\end{figure*}

Figure~\ref{fig:eval-e2e} shows the end-to-end latency of the four models on GB200 under single-batch prefill inference.
We evaluate two fixed-length prompts (2,048 and 8,192 tokens) and three multi-request AgentX prefix-caching batches (1, 4, and 8 requests; 2--228K tokens of context).

Integrated into vLLM, \textsc{PinBeat}, with no on-device tuning, achieves an average speedup of $1.17\times$ (up to $1.42\times$) over stock vLLM.
Although vLLM already combines vendor, open-source kernel libraries and compilers with autotuning, it remains limited by a narrow scheduling space and cycle-centric heuristics.
In contrast, \textsc{PinBeat} jointly optimizes tile configuration, logical ordering, and physical binding under our analytical cycle--power cost model.
The largest gains appear on Nemotron3.5-74B-A9B, a newer architecture with diverse operators (e.g., top-9 expert routing and varying expert counts across layers) that have received less manual tuning in vLLM.
\textsc{PinBeat} adapts automatically to new models and operator shapes without manual efforts.

\subsection{Planning Policy and Cost Model}
\label{sec:eval-model}

\begin{table}[t]
    \centering
    \footnotesize
    \setlength{\tabcolsep}{2.7pt}
    \caption{Planning overhead and ranking accuracy on GB200. Pruned space is constructed by eliminating clearly suboptimal plans from the full search space, and autotuning algorithms were run on the pruned space. Spearman ranking correlation measures ranking accuracy directly, and Regret is the extra latency of \textsc{PinBeat}'s selected plan over the fastest plan.}
    \label{tab:eval-ranking}
    \begin{tabular}{@{}lrrrrr@{}}
        \toprule
         & \multicolumn{3}{c}{\textbf{Planning overhead}} & \multicolumn{2}{c}{\textbf{Ranking}} \\
        \cmidrule(lr){2-4} \cmidrule(l){5-6}
        \textbf{Operator} & Pruned space & Autotuning & Planning & Spearman & Regret \\
        \midrule
        GEMM & 4.4K--5.2K & 30\,min & 42\,ms & 0.81 & 1.96\% \\
        Attention & 0.7K--10.9K & 5\,hours & 365\,ms & 0.78 & 0.99\% \\
        \bottomrule
    \end{tabular}
\end{table}

We evaluate \textsc{PinBeat}'s planning overhead and ranking accuracy against exhaustive on-device measurement on GB200, using four GEMMs (\texttt{M1}--\texttt{M4}) and five prefill attention (\texttt{A1}--\texttt{A5}) workloads.
Table~\ref{tab:eval-ranking} summarizes the results, with per-shape breakdowns in Appendix~\ref{sec:appendix-ranking}.

\paragraph{Planning overhead.}
We compare \textsc{PinBeat}'s analytical planning overhead against autotuning overhead.
However, the full plan space is exceedingly large, with 220K+ plans for just a single Llama3.1-8B GEMM, making it impractical to run autotuning on the full space.
Therefore, we prune the search space by eliminating clearly suboptimal plans (i.e., tiles smaller than $128{\times}128$ per thread block, clusters larger than four thread blocks, and keeping at most six SM budgets per shape) and run autotuning on the pruned space.
As Table~\ref{tab:eval-ranking} shows, the pruned space still contains thousands of plans for each operator, and exhaustive autotuning takes tens of minutes to hours on the GPU.
In contrast, \textsc{PinBeat} plans each shape in tens to hundreds of milliseconds on the Grace CPU (at most 758\,ms), enabled by our closed-form cost model (\S\ref{sec:design-cost-model}), lower-bound pruning (\S\ref{sec:design-planner}), and multi-threaded C++ scoring (\S\ref{sec:impl}).
For dynamic input shapes, \textsc{PinBeat} can pre-plan common shape buckets (as in vLLM) and plan unseen shapes asynchronously on CPU without stalling the GPU.

\paragraph{Ranking accuracy.}
\textsc{PinBeat} is not only fast, but also accurate.
\textsc{PinBeat}'s cost model tracks measured latency closely, achieving strong rank correlation (around 0.8 Spearman) across both operators.
Especially, the plan selected by \textsc{PinBeat} stays within 2\% of the fastest plan on average.
These results confirm that our analytical model accurately captures the key drivers of wall-clock latency---critical-path cycles, average power demand, and transient power spikes.

%% file: sections/related-work.tex
\section{Related Work}
\label{sec:related}

\paragraph{Deep learning compilers and kernel libraries.}
Deep learning compilers such as TVM~\cite{tvm-osdi18,autotvm-neurips18} and ROLLER~\cite{roller-osdi22}, along with tile-based DSLs and kernel libraries~\cite{triton-mapl19,tilelang-iclr26,thunderkittens-iclr25,cutlass-github,deepgemm-github}, generate GPU kernels around hardware-aligned tiling and memory hierarchies.
Recent optimizations follow two main directions.
First, fine-grained pipelining approaches overlap asynchronous data movement with Tensor Core computation~\cite{tilelang-iclr26,pipethreader-osdi25,flashattention4-mlsys26,twill-osdi26,thunderkittens-iclr25}.
Second, kernel fusion and megakernel frameworks merge operators into persistent kernels to eliminate launch overhead and intermediate memory traffic~\cite{flashattention-neurips22,pytorch2-asplos24,flashlight-mlsys26,mirage-osdi25,welder-osdi23,cross-sm-fusion-sosp26,mpk-osdi26,event-tensor-mlsys26}.
Unlike \textsc{PinBeat}, these works optimize only cycle efficiency and rely on manual heuristics or on-device autotuning.
Additionally, \textsc{PinBeat} is orthogonal to them: it decouples die-aware scheduling from compilation and plugs directly into their precompiled tile functions.

\paragraph{Energy and power in ML systems.}
Growing AI power demand~\cite{llm-power-asplos24,meta-160mw-hpca27,mlenergy-benchmark-neurips25,mlenergy-v3-arxiv26} has motivated extensive work on improving performance per watt.
At the system level, prior work uses GPU frequency scaling or power capping to save energy for training~\cite{kareus-osdi26,perseus-sosp24,envpipe-atc23,zeus-nsdi23} and inference serving~\cite{dynamollm-hpca25,muserve-atc24,enertune-sosp26,beam-mlsys26}.
At the kernel level, recent work reduces energy consumption via tile selection~\cite{tile-selection-cgo24} and static-analysis-guided kernel tuning~\cite{flipflop-icse26}.
Meanwhile, PACER~\cite{pacer-arxiv26} and datacenter power-stabilization systems~\cite{power-stabilization-arxiv25} mitigate transient power spikes through firmware-level clamping or hardware-level power management features.
\textsc{PinBeat} takes a complementary, software-only approach.
Without explicit frequency scaling or hardware modifications, it schedules kernels to reduce wasted data-movement energy and power spikes so the GPU naturally sustains higher clock frequencies under its power limit.

%% file: sections/conclusion.tex
\section{Conclusion}
\label{sec:conclusion}

We present \textsc{PinBeat}, a power-centric kernel optimization and execution system for modern GPUs.
We show that cycle efficiency does not equal performance because execution time depends on both cycle count and power-governed frequency.
To capture this interplay, \textsc{PinBeat} combines a decoupled kernel execution abstraction, a hardware profile, an analytical cycle--power planner, and a dynamic in-kernel scheduler.

Today's AI infrastructure---from the chip to the grid---is increasingly power-constrained, and we should optimize around the bottleneck resource: power.
We believe \textsc{PinBeat} is a solid step toward this, and hope it inspires community-wide efforts to rethink how we design and optimize AI systems for the power-constrained future.

%% file: sections/appendices.tex
\section{Motivation Case-Study Details}
\label{sec:appendix-motivation}

\subsection{Row-Major vs.\ Swizzled Tile Traversal}
\label{sec:appendix-swizzle}

\begin{figure}[t]
    \centering
    \includegraphics[width=\linewidth]{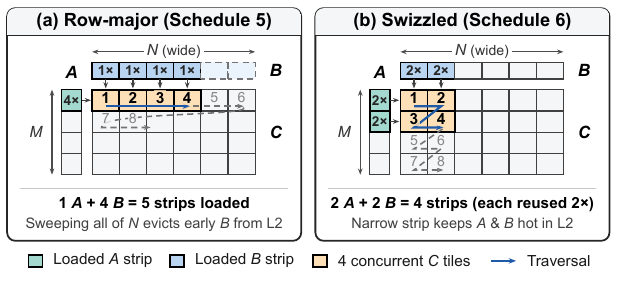}
    \caption{Illustration of L2 input reuse for 4 concurrent output tiles under (a)~row-major traversal (Schedule~5) versus (b)~2D swizzled traversal (Schedule~6, which uses 8-tile swizzling). Swizzling loads fewer unique input strips per wave and keeps $B$ strips hot in L2 across consecutive waves.}
    \label{fig:swizzle-reuse}
\end{figure}

Figure~\ref{fig:swizzle-reuse} illustrates why 2D swizzling (Schedule~6 in Table~\ref{tab:tiebreaker}) cuts HBM traffic relative to row-major traversal (Schedule~5) when $N$ is wide.
For 4 concurrent output tiles in $C$, row-major order loads 1 row-strip of $A$ and 4 column-strips of $B$ (5 strips total), and sweeping across all of $N$ evicts early $B$ strips from L2 before the next row can reuse them.
Arranging the same 4 tiles as a $2{\times}2$ swizzled block loads 2 strips of $A$ and 2 strips of $B$ (4 strips total, each reused $2{\times}$), and continuing down the narrow column strip keeps $B$ hot in L2 across consecutive waves.

\subsection{Per-Pipeline Cycle and Power Breakdown}
\label{sec:appendix-pipeline-breakdown}

\begin{figure*}[t]
    \centering
    \includegraphics[width=0.5171\textwidth]{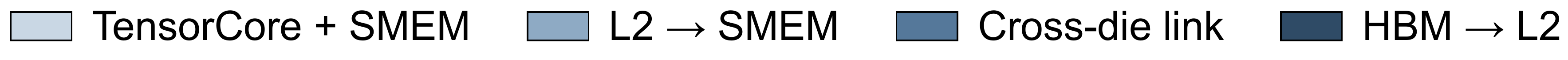}\\[2pt]
    \begin{subfigure}[t]{0.3018\textwidth}
        \centering
        \includegraphics[width=\linewidth]{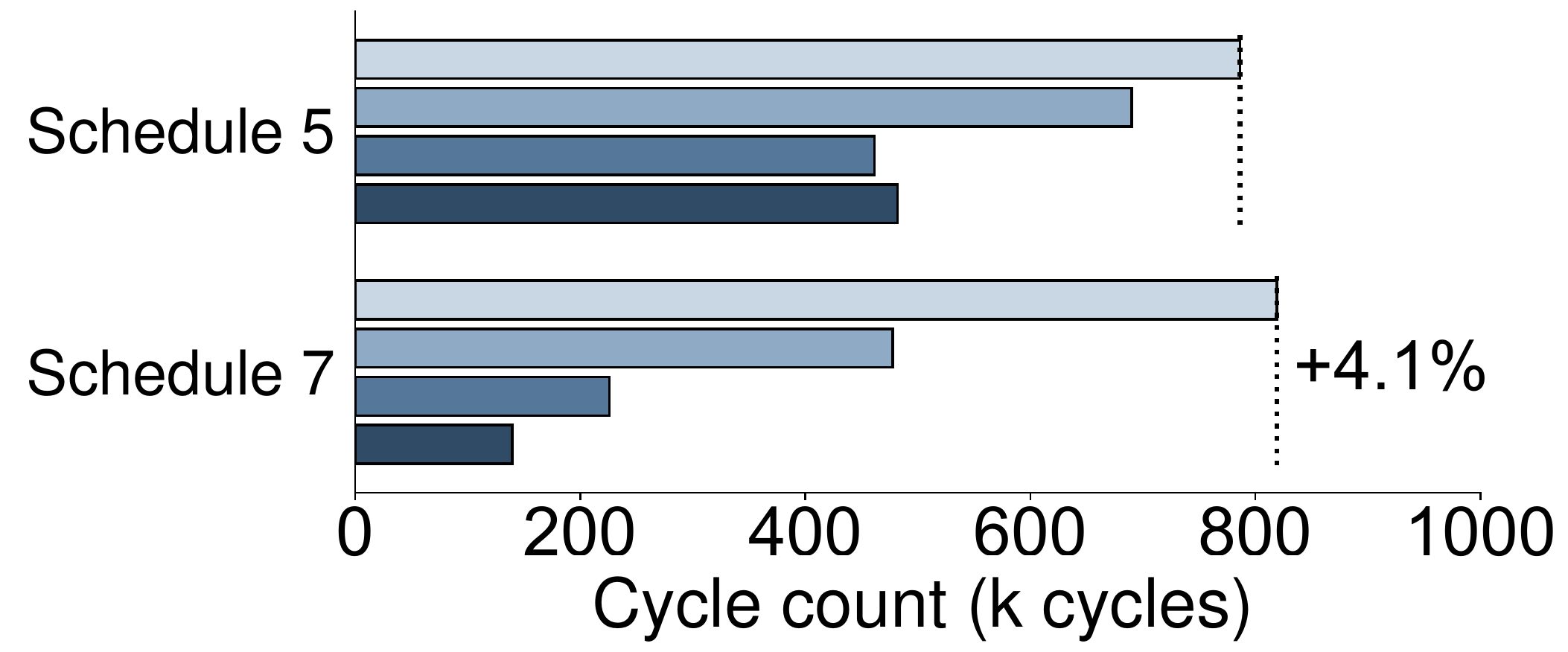}
        \label{fig:tiebreaker-tradeoff-cycles}
    \end{subfigure}%
    \hspace{0.02\textwidth}%
    \begin{subfigure}[t]{0.2870\textwidth}
        \centering
        \includegraphics[width=\linewidth]{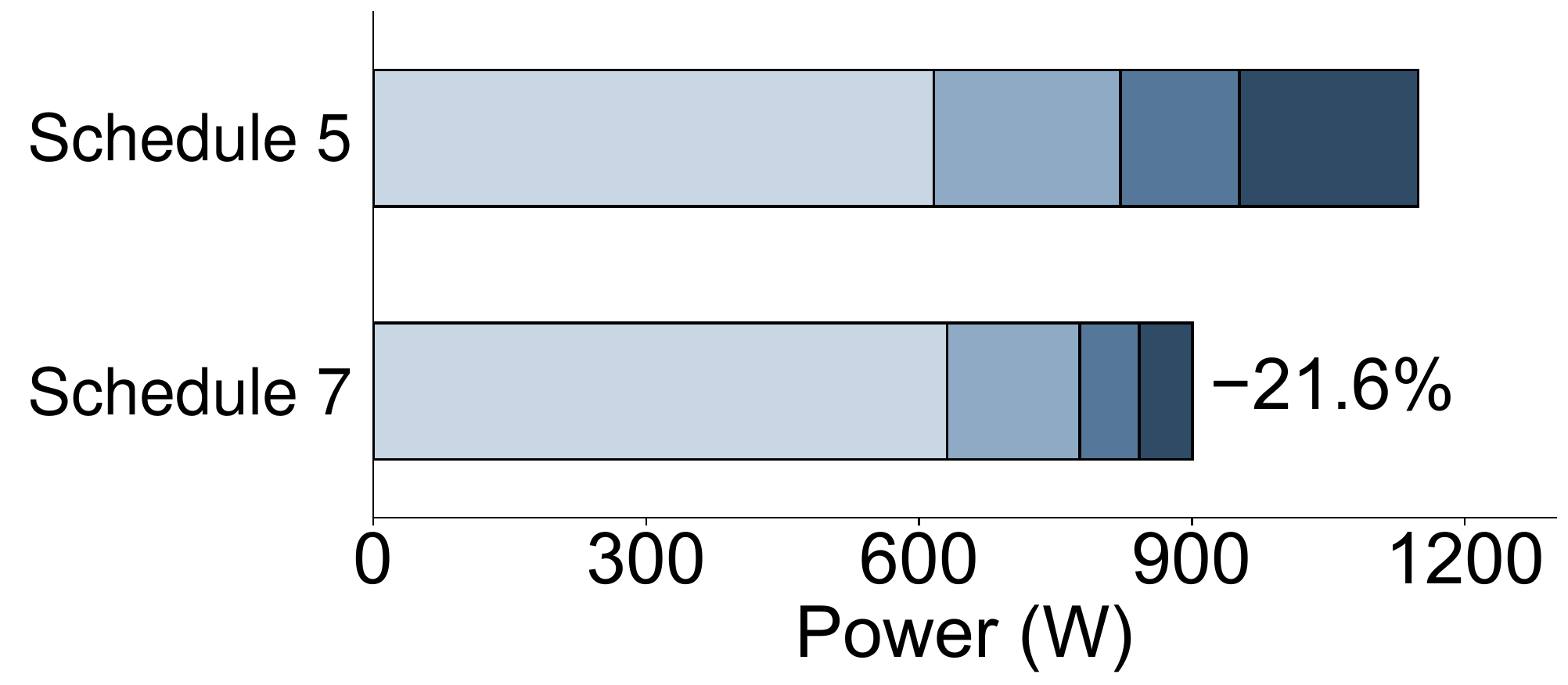}
        \label{fig:tiebreaker-tradeoff-power}
    \end{subfigure}%
    \hspace{0.02\textwidth}%
    \begin{subfigure}[t]{0.2981\textwidth}
        \centering
        \includegraphics[width=\linewidth]{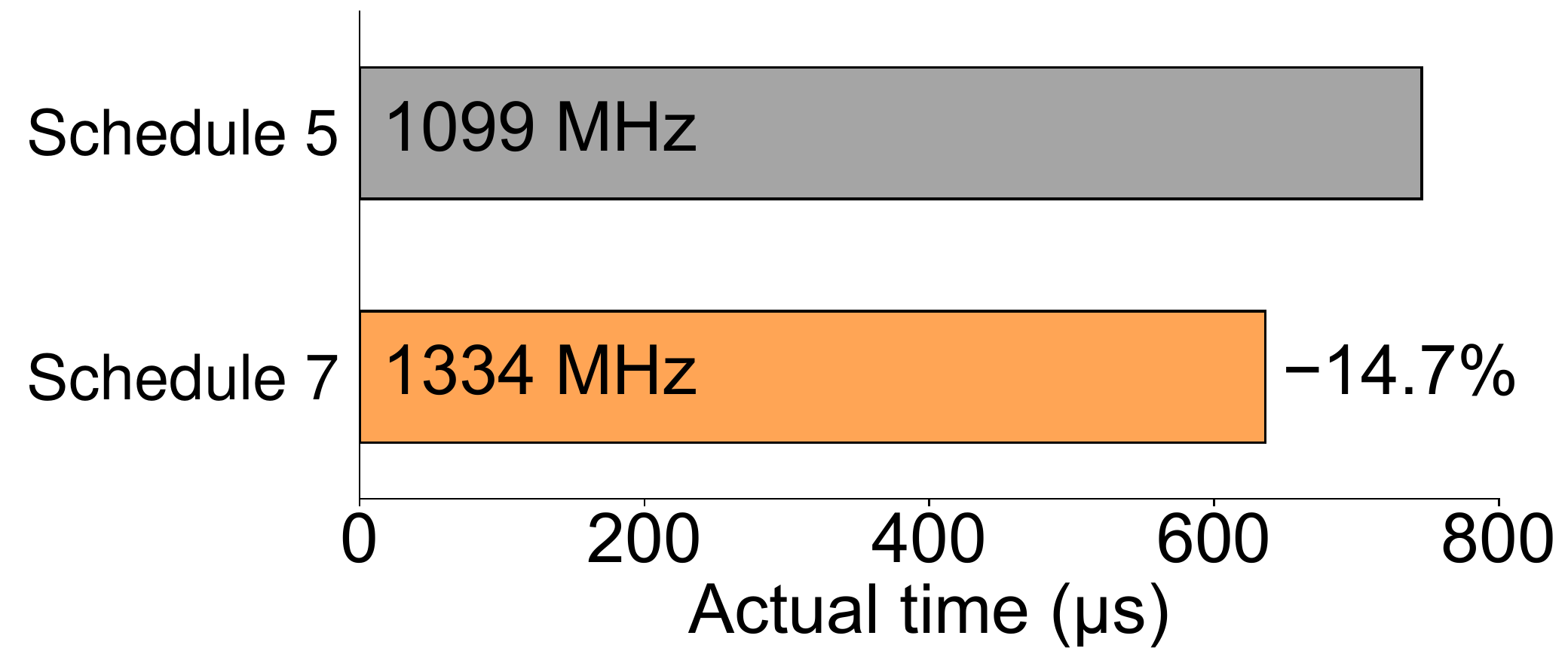}
        \label{fig:tiebreaker-tradeoff-time}
    \end{subfigure}
    \vspace{-0.2in}
    \caption{Iso-frequency cycle count (\emph{max} across pipelines), power demand (\emph{sum} across pipelines), and actual execution time with sustained average frequency of Schedules~5 and~7. Per-pipeline cycles and power are derived from NCU-profiled volumes and the microbenchmarked costs in Table~\ref{tab:pipeline-costs}.}
    \label{fig:tiebreaker-tradeoff}
\end{figure*}

Figure~\ref{fig:tiebreaker-tradeoff} shows the per-pipeline cycle count (\emph{max} across pipelines), power demand (\emph{sum} across pipelines), and actual execution time for Schedules~5 and~7 from Table~\ref{tab:tiebreaker}.

\section{Derivation of Cycle--Power Cost Function}
\label{sec:appendix-objective}

We derive the composite cycle--power cost function (Equation~\ref{eq:cost-objective}) for a candidate execution plan $S$ executing under a dynamic power cap $P_{\text{cap}}$.
Wherever unambiguous, we omit the plan argument $S$ for brevity.

Let $f_{\mathrm{ref}}$ denote a reference clock frequency and $E_{\mathrm{ref}}$ the total dynamic energy measured at that frequency.
Also, the GPU's dynamic power draw $P_{\text{dynamic}}$ scales super-linearly with frequency as $P_{\text{dynamic}} \propto f^{1+\alpha}$, where $\alpha > 0$ is a hardware-dependent constant.
For power-limited workloads, assuming constant static power, the GPU's dynamic power will hit $P_{\text{cap}}$ and the GPU's frequency will stabilize at its sustained frequency $f^*$.

Therefore, we set the GPU's dynamic power draw to $P_{\text{cap}}$, which is dynamic energy divided by wall-clock execution time $t = C / f^*$:
\begin{equation}
P_{\text{cap}} = \frac{E_{\mathrm{ref}} \, (f^*/f_{\mathrm{ref}})^{\alpha}}{C/f^*} = \frac{E_{\mathrm{ref}}}{C f_{\mathrm{ref}}^{\alpha}} \, (f^*)^{1+\alpha}
\end{equation}
Substituting $f^* = C/t$ and rearranging based on wall-clock execution time $t$ yields:
\begin{equation}
t^{1+\alpha} = \underbrace{\left( \frac{1}{P_{\text{cap}} \, f_{\mathrm{ref}}^{\alpha}} \right)}_{\text{constant per problem}} \cdot C^{\alpha} \cdot E_{\mathrm{ref}}
\label{eq:appendix-time-scaling}
\end{equation}
Because the leading factor is positive and constant across candidate plans, and $1+\alpha > 0$, $t$ is strictly increasing in $C^{\alpha} E_{\mathrm{ref}}$.

Finally, multiplying by the power-spike correction factor $\tau$ to account for transient power spikes from uneven wave occupation yields the cycle--power cost model in Equation~\ref{eq:cost-objective}.

\section{Multi-Domain Traffic Model}
\label{sec:appendix-traffic}

To evaluate total dynamic energy $E_{\mathrm{ref}}(S)$, \textsc{PinBeat} analytically derives the byte volumes of the four schedule-dependent memory tiers---local L2 reads, cluster multicast copies, cross-die transfers, and HBM fetches---in $O(1)$ closed form from the tile configuration, work-unit grid, \texttt{LogicalOrder}, and \texttt{PhysicalBinding} (\S\ref{sec:design-kernel-abs}).
At a high level, the model first computes local L2 reads and cluster multicast copies directly from each work unit's slice reads and the cluster shape.
It then derives cross-die and HBM traffic through a four-step chain: estimating (1)~the active slice footprint of a single wave, (2)~how much of each slice is cached or duplicated across each domain's local L2, (3)~the L2 reuse distance between consecutive uses of a slice to predict capacity misses, and (4)~the resulting cross-die refills and HBM fetches.

\paragraph{L2 reads and multicast traffic.}
Each work unit records the intrinsic read volume $b_{\text{read}}(s)$ of every input tensor slice $s$ it loads into shared memory, independent of cluster placement.
Combining the tile configuration's cooperating thread blocks per work unit with \texttt{PhysicalBinding}'s \texttt{cluster\_shape} determines how many work units are co-located in one hardware cluster.
For an input tensor slice $s$, its multicast factor $m(s, \texttt{cluster\_shape})$ is the number of co-located work units in the cluster that share the same logical slice key (or $1$ if the slice is not multicastable).
Because hardware multicast fetches a shared slice from local L2 once and broadcasts it to all $m(s, \texttt{cluster\_shape})$ participating work units, the total local L2 read volume $B_{\text{L2}}$ and extra cluster multicast volume $B_{\text{mcast}}$ across all $T$ work units are given by:
\begin{equation}
\begin{aligned}
B_{\text{L2}} &= T \cdot \sum_{s} \frac{b_{\text{read}}(s)}{m(s, \texttt{cluster\_shape})}, \\
B_{\text{mcast}} &= T \cdot \sum_{s} b_{\text{read}}(s) - B_{\text{L2}}
\end{aligned}
\label{eq:appendix-l2-mcast}
\end{equation}

\paragraph{(1)~Wave footprint.}
The \emph{wave footprint} is the number of distinct input tensor slices concurrently accessed by a single wave of active workers.
Let $E_o$ and $E_i$ denote the outer and inner loop extents (i.e., the number of work units along the outer and inner traversal axes of the work-unit grid).
Given a swizzle group size $g$ (\texttt{group\_size}) and $W$ concurrent work units per wave (with $1 \le g \le W$), a single wave touches
\begin{equation}
N_i = \min(E_i, W/g), \qquad N_o = \min(E_o, \max(g, W/E_i))
\label{eq:appendix-wave-footprint}
\end{equation}
distinct inner-dimension and outer-dimension input tensor slices, respectively.

\paragraph{(2)~Domain L2 occupancy.}
On a GPU with $D$ domains (compute dies), we define the \emph{domain L2 occupancy} $o_d(s) \in [0, 1]$ as the expected fraction of an input tensor slice $s$ resident in domain $d$'s local L2 cache within a wave.
Let $R$ denote the number of concurrent work units in a wave that read slice $s$ ($R = N_i$ for an outer slice and $R = N_o$ for an inner slice).
Under \texttt{Shared} (die-oblivious) domain binding, each of the $R$ reader work units lands on a random domain out of $D$ domains.
For a given domain $d$, a single reader work unit lands outside domain $d$ with probability $1 - 1/D$, and none of the $R$ reader work units land on domain $d$ with probability $(1 - 1/D)^R$.
Thus, domain $d$ has at least one local reader---and directly fetches and caches the slice in its local L2---with probability:
\begin{equation}
p_d(s) = 1 - \left(1 - \frac{1}{D}\right)^R
\label{eq:appendix-reader-prob}
\end{equation}
Even when no worker in domain $d$ reads $s$ directly (with probability $1 - p_d(s)$), a fraction $1/D$ of the slice is physically homed in domain $d$'s HBM and is still allocated in its local L2 when fetched by remote domains.
Combining direct local reads and home-memory allocation yields the domain L2 occupancy:
\begin{equation}
o_d(s) = p_d(s) + \frac{1 - p_d(s)}{D}
\label{eq:appendix-domain-occupancy}
\end{equation}
Under \texttt{Partition} (die-aware) domain binding, splitting an operator axis across domains pins the corresponding input tensor slices to a single owning domain, giving $p_d(s) = 1$ on the owning domain and $p_d(s) = 0$ on all other domains.
This incurs only the $1/D$ home-allocation occupancy on remote domains and eliminates redundant cross-die reader copies.

\paragraph{(3)~Reuse distance and L2 miss curve.}
To determine what fraction of slice re-reads hit in each domain's L2 cache, we compute the \emph{reuse distance} $\delta_d$, defined as the volume of data entering domain $d$'s L2 during the \emph{reuse window} between two consecutive uses of a slice:
\begin{equation}
\delta_d = \sum_{s \in \text{window}} b_s \cdot o_d(s) + \frac{B_{\text{out,window}}}{D}
\label{eq:appendix-reuse-distance}
\end{equation}
where $b_s$ is the slice size in bytes and $B_{\text{out,window}}/D$ is the per-domain output writeback footprint during the window.
For an \emph{outer input tensor}, whose slices stay active across consecutive waves as workers sweep across the inner dimension, the reuse window is a single \emph{wave window} comprising the active outer slices, the newly streamed inner slices, and the wave's output writebacks.
For an \emph{inner input tensor}, whose slices are reused only after completing an entire swizzle group, the reuse window spans a full \emph{group window} comprising all $E_i$ inner slices, the current group's outer slices, and the group's output writebacks.
Comparing $\delta_d$ against the effective per-domain L2 capacity $K_{\text{L2}}$ from the hardware profile (\S\ref{sec:design-hw-abs}), the fraction of re-reads that miss in L2 follows the capacity miss curve:
\begin{equation}
\mathrm{miss}(\delta_d) = \max\left(0,\ 1 - \frac{K_{\text{L2}}}{\delta_d}\right)
\label{eq:appendix-l2-miss}
\end{equation}

\paragraph{(4)~Cross-die and HBM traffic.}
Over the entire kernel execution, each slice $s$ is accessed once on its initial compulsory first-touch read and then re-accessed $r_s$ times across subsequent passes, where $r_s = E_i/N_i - 1$ for an outer slice and $r_s = E_o/N_o - 1$ for an inner slice.
For domain $d$, which directly requests slice $s$ with probability $p_d(s)$, its total external L2 refill demand for $s$ is the sum of its first-touch read and its capacity-missed re-reads:
\begin{equation}
\mathrm{Refill}_d(s) = p_d(s) \cdot b_s \cdot \big(1 + r_s \cdot \mathrm{miss}(\delta_d)\big)
\label{eq:appendix-refill}
\end{equation}
Because a fraction $1 - 1/D$ of each slice is physically homed on remote domains, refilling those missed bytes must traverse the cross-die link, while each domain's $1/D$ home fraction of slice $s$ is fetched from off-chip HBM once on its first touch and once for each missed re-read pass in that domain's L2.
Summing across all slices and domains yields the total cross-die traffic $B_{\text{cross}}$ and HBM traffic $B_{\text{HBM}}$:
\begin{equation}
\begin{aligned}
B_{\text{cross}} &= \sum_{d=1}^{D} \sum_{s} \mathrm{Refill}_d(s) \cdot \left(1 - \frac{1}{D}\right), \\
B_{\text{HBM}} &= \sum_{d=1}^{D} \sum_{s} \frac{b_s}{D} \cdot \big(1 + r_s \cdot \mathrm{miss}(\delta_d)\big)
\end{aligned}
\label{eq:appendix-cross-dram}
\end{equation}
Because Equations~\ref{eq:appendix-l2-mcast}--\ref{eq:appendix-cross-dram} depend only on loop extents and schedule parameters, the multi-domain traffic model evaluates all memory-tier byte volumes in $O(1)$ closed form per candidate plan.

\paragraph{Generalization to non-uniform workloads.}
For workloads with non-uniform problem dimensions or variable-cost work units (\S\ref{sec:design-generalization}), the multi-domain traffic model applies the same domain L2 occupancy (Equation~\ref{eq:appendix-domain-occupancy}), capacity-miss curve (Equation~\ref{eq:appendix-l2-miss}), and refill accounting (Equations~\ref{eq:appendix-refill}--\ref{eq:appendix-cross-dram}) at a finer granularity:
\begin{denseitemize}
    \item \textbf{Ragged multi-group workloads.}
    For ragged multi-group workloads (\eg, Grouped GEMM), each group forms a dense sub-grid with its own loop extents.
    The model evaluates Equations~\ref{eq:appendix-wave-footprint}--\ref{eq:appendix-cross-dram} independently for each sub-grid using the active workers assigned to that group and sums the resulting traffic across all groups, where groups pinned to a single domain under \texttt{Partition} take private occupancy ($p_d = 1$ on the owning domain and $p_d = 0$ elsewhere).

    \item \textbf{Variable-cost work units.}
    For variable-cost work units (\eg, FlashAttention), work units are organized into \emph{shared-slice streams}, where each stream $k$ is a sequence of work units that sweep across the same shared input tensor slices (\eg, all query work units belonging to a given request and KV head, which share the same KV slices).
    Because work units within a stream have variable durations and reuse input tensor slices along the execution timeline rather than across uniform waves, the model measures reuse distance over the cycle interval $\Delta$ between two consecutive readers of a shared slice:
    \begin{equation}
    \begin{aligned}
    \delta_d &= \min\left(\sum_{k \in \text{live}} U_k(\Delta) + B_{\text{done}},\ F_{\text{shared}}\right) \cdot o_d \\
             &\quad + \frac{\Delta}{C(S)} \cdot B_{\text{once},d}
    \end{aligned}
    \label{eq:appendix-stream-reuse}
    \end{equation}
    Equation~\ref{eq:appendix-stream-reuse} sums two sources of data entering domain $d$'s L2 during $\Delta$ that can evict the shared slice.
    First, concurrently executing streams bring in their shared input tensor slices: each currently active stream $k \in \text{live}$ touches a shared-slice footprint $U_k(\Delta)$ during $\Delta$, while streams that finished during $\Delta$ contribute their shared footprint $B_{\text{done}}$.
    Because the distinct shared bytes accessed cannot exceed the total shared-slice footprint $F_{\text{shared}}$, their aggregate volume is capped at $F_{\text{shared}}$ and scaled by domain $d$'s L2 occupancy $o_d$ (where \texttt{Partition} along the stream axes pins each stream privately to a single domain).
    Second, non-reused data that is read or written only once (\eg, query slices and output writebacks, with total per-domain volume $B_{\text{once},d}$ over the kernel duration $C(S)$) flows through domain $d$'s L2 in proportion to the elapsed time fraction $\Delta / C(S)$.
\end{denseitemize}

\begin{figure*}[t]
    \centering
    \includegraphics[width=0.95\textwidth]{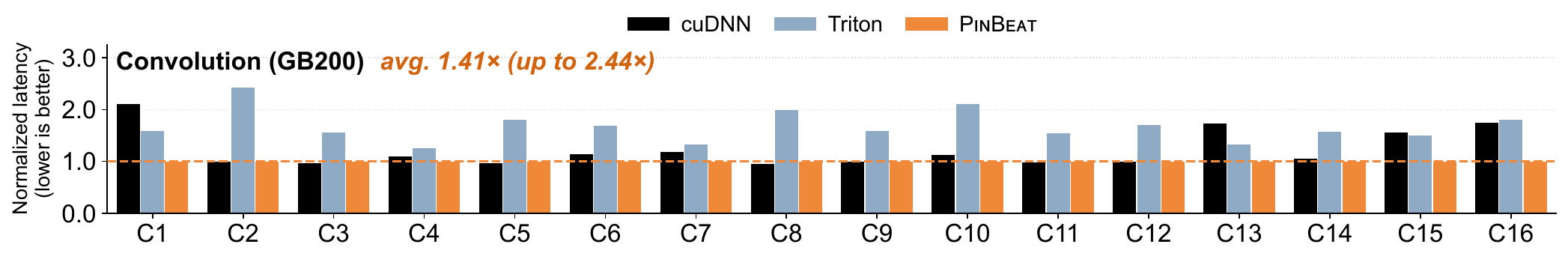}
    \vspace{-0.1in}
    \caption{Normalized latency of FP8 forward convolution across 16 ResNet-50 layers (\texttt{C1}--\texttt{C16}, batch size 128) on GB200, relative to \textsc{PinBeat} (lower is better). Table~\ref{tab:appendix-conv} lists the layer configurations.}
    \label{fig:appendix-conv}
\end{figure*}

\section{Offline Hardware Profiling}
\label{sec:appendix-characterization}

\textsc{PinBeat} profiles each target GPU architecture once offline via an automated microbenchmark suite that generates the portable hardware profile used by the planner (\S\ref{sec:design-hw-abs}).

\paragraph{Per-tier dynamic energy costs.}
To obtain the unit dynamic energy costs $e_\ell$ for compute and each memory tier at a locked reference clock frequency $f_{\mathrm{ref}}$, the suite isolates each tier using targeted CUDA microbenchmarks that run one persistent thread block per SM across steady-state NVML~\cite{nvml} measurement windows preceded by cooldown and warmup intervals.
We set the reference frequency at $1200$\,MHz on GB200 and $1500$\,MHz on Rubin.
For each microbenchmark, the suite subtracts the idle baseline power measured via a hardware-timer sleep kernel, and divides the resulting incremental dynamic energy by the verified work volume:
\begin{denseitemize}
    \item \textbf{Shared memory and local L2.}
    Shared-memory (SMEM) and local L2 energy costs are measured by streaming rotating reads over a 64\,KiB shared-memory buffer and an L2-resident buffer sized to one-eighth of the L2 cache, respectively.

    \item \textbf{Hardware multicast.}
    To separate hardware multicast delivery from local L2 reads, the suite issues asynchronous bulk multicast copies across cluster sizes $c \in \{1, 2, 4\}$.
    Because a hardware multicast over $c$ thread blocks delivers each L2 byte into the shared memory of all $c$ participating thread blocks, each byte delivered to shared memory incurs $1$ unit of cluster-fabric delivery work and an L2 read fraction $r = 1/c \in \{1, 1/2, 1/4\}$.
    The suite fits a linear model $E(r) = a + b r$ to the measured energy per delivered shared-memory byte, where the intercept $a$ yields the incremental hardware multicast delivery cost ($e_{\text{mcast}} = a$).

    \item \textbf{HBM and cross-die transfers.}
    To isolate HBM and cross-die energy costs on multi-die GPUs, the suite must prevent the hardware address mapping from mixing local and cross-die traffic.
    Because the address mapping interleaves blocks across dies within each 2\,MiB page, a lightweight memory-homing probe first classifies the physical home die of the 4\,KiB blocks in each page by timing cold loads from a known die.
    To measure HBM energy without cross-die transfers, each die streams only its own local-homed blocks from an HBM-sized buffer that exceeds L2 capacity, and the suite subtracts local L2 energy from the measured total to obtain the incremental HBM refill cost.
    To measure cross-die energy without HBM accesses, the home die first writes to its own L2-resident home blocks to invalidate any cached copy in the peer die's L2, after which the peer die reads those remote-homed blocks from the home L2 over the cross-die link; subtracting a control benchmark with the same home-die write followed by a local home-die read yields the incremental cross-die transfer cost.

    \item \textbf{Compute (FLOPs).}
    Compute energy is measured by executing a reference compute-bound GEMM at the locked frequency $f_{\mathrm{ref}}$, subtracting idle baseline power and the model-accounted memory-tier energy, and dividing by the total FLOPs executed.
\end{denseitemize}

\paragraph{Effective per-domain L2 capacity.}
To characterize the effective per-domain L2 capacity $K_{\text{L2}}$, the suite runs a cold-cache capacity scan under NCU~\cite{ncu}.
Because the hardware address mapping interleaves blocks evenly across dies, a contiguous buffer of size $2h$ contains $h$ bytes homed on each die.
In each step of the scan, one die reads the entire $2h$ buffer from cold HBM, which populates the $h$ remote-homed bytes into the peer die's L2 slice under the hardware's home-allocation policy.
The peer die then reads those $h$ locally homed bytes: as long as $h$ fits within the peer die's effective L2 capacity, these reads hit in L2 without triggering extra HBM traffic, whereas exceeding the capacity causes earlier blocks to be evicted and refilled from HBM.
The suite sweeps $h$ and records the effective capacity $K_{\text{L2}}$ as the footprint threshold where the NCU-measured HBM refill miss fraction exceeds $5\%$.

\paragraph{Power--frequency response parameters.}
To characterize the frequency--power scaling exponent $\alpha$ and the power-spike penalty weight $\lambda$, the suite sweeps the active worker budget across both full-wave and partial-wave configurations on a reference GEMM.
Each configuration is first executed at the locked reference frequency $f_{\mathrm{ref}}$ to measure its iso-frequency dynamic energy $E_{\mathrm{ref}}$, and then re-executed unlocked under the hardware power cap to record its sustained operating frequency and actual wall-clock latency.
The suite then performs a regression fit of $(\alpha, \lambda)$ against the observed execution times using the cycle--power objective (Equation~\ref{eq:cost-objective}).

\paragraph{Per-tile cycle efficiency.}
Finally, to characterize per-tile cycle efficiency, the suite benchmarks each candidate tile configuration's compiled tile function on synthetic full-wave problem shapes at the locked reference frequency $f_{\mathrm{ref}}$, recording steady-state FLOPs per cycle per worker.

\section{Convolution Performance on NVIDIA GB200}
\label{sec:appendix-conv}

To test \textsc{PinBeat} beyond Transformer and state-space operators, we evaluate FP8 forward convolution (NHWC layout) on GB200 across 16 ResNet-50~\cite{resnet-cvpr16} layers at batch size 128---four per stage from \texttt{conv2\_x} to \texttt{conv5\_x} (\texttt{C1}--\texttt{C16} in Table~\ref{tab:appendix-conv}).
We compare \textsc{PinBeat} against cuDNN~\cite{cudnn-arxiv14} and Triton~\cite{triton-mapl19} under the same measurement methodology as \S\ref{sec:eval-setup}; TileLang does not provide an SM100 convolution kernel.

Figure~\ref{fig:appendix-conv} shows the normalized execution latency across \texttt{C1}--\texttt{C16}.
Without on-device tuning, \textsc{PinBeat} achieves an average speedup of $1.19\times$ over cuDNN (up to $2.11\times$) and $1.66\times$ over Triton (up to $2.44\times$).
These gains confirm that \textsc{PinBeat}'s execution abstraction and cycle--power planner generalize cleanly to CNN workloads.

\begin{table}[t]
    \centering
    \scriptsize
    \setlength{\tabcolsep}{3pt}
    \renewcommand{\arraystretch}{1.15}
    \caption{ResNet-50 FP8 forward convolution configurations (NHWC, batch size 128) evaluated in Figure~\ref{fig:appendix-conv}. $H{\times}W$ is input spatial size, $C$ and $K$ are input and output channels, $3{\times}3$ filters use padding~1, and \emph{Calls} counts occurrences per forward pass.}
    \label{tab:appendix-conv}
    \begin{tabular}{@{}llrrrcrr@{}}
        \toprule
        \textbf{Label} & \textbf{Stage} & $H{\times}W$ & $C$ & $K$ & \textbf{Filter} & \textbf{Stride} & \textbf{Calls} \\
        \midrule
        \texttt{C1} & conv2\_x & $56{\times}56$ & 64 & 64 & $1{\times}1$ & 1 & 1 \\
        \texttt{C2} &  & $56{\times}56$ & 64 & 64 & $3{\times}3$ & 1 & 3 \\
        \texttt{C3} &  & $56{\times}56$ & 64 & 256 & $1{\times}1$ & 1 & 4 \\
        \texttt{C4} &  & $56{\times}56$ & 256 & 64 & $1{\times}1$ & 1 & 2 \\
        \addlinespace[2pt]
        \texttt{C5} & conv3\_x & $56{\times}56$ & 128 & 128 & $3{\times}3$ & 2 & 1 \\
        \texttt{C6} &  & $28{\times}28$ & 128 & 512 & $1{\times}1$ & 1 & 4 \\
        \texttt{C7} &  & $28{\times}28$ & 512 & 128 & $1{\times}1$ & 1 & 3 \\
        \texttt{C8} &  & $28{\times}28$ & 128 & 128 & $3{\times}3$ & 1 & 3 \\
        \addlinespace[2pt]
        \texttt{C9} & conv4\_x & $28{\times}28$ & 256 & 256 & $3{\times}3$ & 2 & 1 \\
        \texttt{C10} &  & $14{\times}14$ & 256 & 1024 & $1{\times}1$ & 1 & 6 \\
        \texttt{C11} &  & $14{\times}14$ & 1024 & 256 & $1{\times}1$ & 1 & 5 \\
        \texttt{C12} &  & $14{\times}14$ & 256 & 256 & $3{\times}3$ & 1 & 5 \\
        \addlinespace[2pt]
        \texttt{C13} & conv5\_x & $14{\times}14$ & 512 & 512 & $3{\times}3$ & 2 & 1 \\
        \texttt{C14} &  & $7{\times}7$ & 512 & 2048 & $1{\times}1$ & 1 & 3 \\
        \texttt{C15} &  & $7{\times}7$ & 2048 & 512 & $1{\times}1$ & 1 & 2 \\
        \texttt{C16} &  & $7{\times}7$ & 512 & 512 & $3{\times}3$ & 1 & 2 \\
        \bottomrule
    \end{tabular}
\end{table}

\section{End-to-End Performance on NVIDIA \mbox{Rubin}}
\label{sec:appendix-rubin-e2e}

\begin{figure}[t]
    \centering
    \includegraphics[width=\columnwidth]{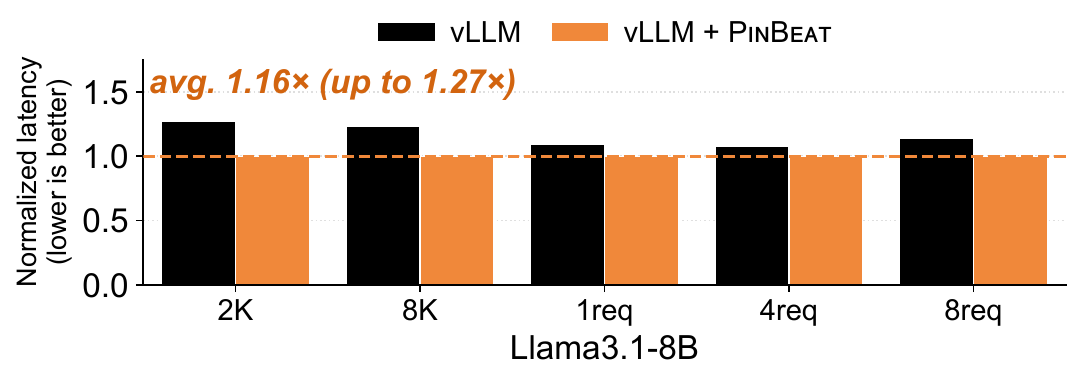}
    \vspace{-0.25in}
    \caption{Normalized end-to-end prefill latency of Llama3.1-8B in vLLM and \textsc{PinBeat} on Rubin (lower is better).}
    \label{fig:appendix-rubin-e2e}
\end{figure}

Figure~\ref{fig:appendix-rubin-e2e} shows the end-to-end prefill latency of Llama3.1-8B on Rubin under the same vLLM setup, workloads, and methodology as GB200 (\S\ref{sec:eval-e2e}).
Using only Rubin's offline hardware profile (\S\ref{sec:design-hw-abs}) and zero on-device tuning, \textsc{PinBeat} achieves an average speedup of $1.16\times$ over stock vLLM (up to $1.27\times$), exceeding its $1.10\times$ average speedup (up to $1.14\times$) on GB200.

\section{Evaluated Operator Configurations}
\label{sec:appendix-shapes}

Tables~\ref{tab:appendix-models}--\ref{tab:appendix-attention} specify every operator configuration evaluated in Figure~\ref{fig:eval-operators}, using the labels of the figure.
Table~\ref{tab:appendix-models} lists the per-model attention, linear-attention, and MoE parameters, and Tables~\ref{tab:appendix-gemm}, \ref{tab:appendix-grouped}, and~\ref{tab:appendix-attention} list the shapes of GEMM, grouped GEMM, and attention operators, respectively.
GEMM and grouped GEMM run in FP8 with identical configurations on GB200 and Rubin, and all attention variants run in BF16.
The multi-request prefill workloads replay prefix-caching requests from AgentX traces (Table~\ref{tab:appendix-agentx}).

\paragraph{FP8 quantization scaling.}
FP8 matrix multiplication pairs low-precision 8-bit values with higher-precision scaling factors, either at coarse \emph{per-tensor} granularity (one scale per tensor) or at finer \emph{blockwise} granularity (one scale per fixed-size block of elements, such as $128{\times}128$ weight blocks and $1{\times}128$ activation blocks).
For the operator-level evaluation (Figure~\ref{fig:eval-operators}), we use per-tensor FP8 scaling across all GEMM and grouped GEMM benchmarks to ensure a consistent comparison across baselines, as some baselines lack full blockwise support (\eg, cuBLAS does not support blockwise FP8 scaling, and DeepGEMM does not support FP32 block scaling factors).
For the end-to-end evaluation (Figure~\ref{fig:eval-e2e}), we use each model's deployment scaling scheme: Llama3.1-8B uses per-tensor scaling matching its official FP8 checkpoint, Qwen3.8-27B and Qwen3.6-35B-A3B use blockwise scaling matching their official FP8 checkpoints, and Nemotron3.5-74B-A9B---which has no official FP8 checkpoint---also uses blockwise scaling.

\begin{table}[!htb]
    \centering
    \scriptsize
    \setlength{\tabcolsep}{3pt}
    \renewcommand{\arraystretch}{1.15}
    \caption{Model parameters of the evaluated operators. Attention: query/KV heads, head dimension. GDN: query-key/value heads, head dimension. Mamba-2: heads, head dimension (state dimension 128, 8 groups). MoE: experts per layer $E$, experts per token $k$.}
    \label{tab:appendix-models}
    \begin{tabular}{@{}llll@{}}
        \toprule
        \textbf{Model} & \textbf{Attention} & \textbf{Linear attention} & \textbf{MoE} \\
        \midrule
        Llama3.1-8B & 32/8, 128 & -- & -- \\
        Qwen3.8-27B & 24/4, 256 & GDN, 16/48, 128 & -- \\
        Qwen3.6-35B-A3B & 16/2, 256 & GDN, 16/32, 128 & $E{=}256$, $k{=}8$ \\
        Nemotron3.5-74B-A9B & 32/2, 128 & Mamba-2, 128, 64 & $E{=}240$--$496$, $k{=}9$ \\
        \bottomrule
    \end{tabular}
\end{table}

\begin{table}[!htb]
    \centering
    \scriptsize
    \setlength{\tabcolsep}{3pt}
    \renewcommand{\arraystretch}{1.15}
    \caption{GEMM configurations ($M{\times}K$ activations, $N{\times}K$ weights) of Figure~\ref{fig:eval-operators}, identical on GB200 and Rubin.}
    \label{tab:appendix-gemm}
    \begin{tabular}{@{}lllrrr@{}}
        \toprule
        \textbf{Label} & \textbf{Model} & \textbf{Projection} & $M$ & $N$ & $K$ \\
        \midrule
        \texttt{M1} & Llama3.1-8B & \texttt{in\_proj\_qkv} & 2048 & 6144 & 4096 \\
        \texttt{M2} &  & \texttt{gate\_up\_proj} & 2048 & 28672 & 4096 \\
        \texttt{M3} &  & \texttt{out\_proj} & 8192 & 4096 & 4096 \\
        \texttt{M4} &  & \texttt{down\_proj} & 8192 & 4096 & 14336 \\
        \addlinespace[2pt]
        \texttt{M5} & Qwen3.8-27B & \texttt{in\_proj\_qkvz} & 2048 & 16384 & 5120 \\
        \texttt{M6} &  & \texttt{down\_proj} & 2048 & 5120 & 17408 \\
        \texttt{M7} &  & \texttt{out\_proj} & 8192 & 5120 & 6144 \\
        \texttt{M8} &  & \texttt{gate\_up\_proj} & 8192 & 34816 & 5120 \\
        \addlinespace[2pt]
        \texttt{M9} & Qwen3.6-35B-A3B & \texttt{in\_proj\_qkvz} & 2048 & 12288 & 2048 \\
        \texttt{M10} &  & \texttt{in\_proj\_qkv} & 8192 & 9216 & 2048 \\
        \texttt{M11} &  & \texttt{out\_proj} & 8192 & 2048 & 4096 \\
        \texttt{M12} &  & \texttt{shared\_down\_proj} & 8192 & 2048 & 512 \\
        \addlinespace[2pt]
        \texttt{M13} & Nemotron3.5-74B-A9B & \texttt{linear\_in\_proj} & 2048 & 18560 & 4096 \\
        \texttt{M14} &  & \texttt{shared\_up\_proj} & 2048 & 5376 & 4096 \\
        \texttt{M15} &  & \texttt{fc2\_latent\_proj} & 2048 & 4096 & 1024 \\
        \texttt{M16} &  & \texttt{linear\_out\_proj} & 8192 & 4096 & 8192 \\
        \bottomrule
    \end{tabular}
\end{table}

\begin{table}[!htb]
    \centering
    \scriptsize
    \setlength{\tabcolsep}{2.2pt}
    \renewcommand{\arraystretch}{1.15}
    \caption{Grouped GEMM configurations of Figure~\ref{fig:eval-operators}, identical on GB200 and Rubin. Layer: the MoE layer whose expert count (and, for real routing, LMSYS-Chat-1M routing trace) is used; $N$, $K$: per-expert dimensions; $Q$: tokens, each routed to $k$ experts (Table~\ref{tab:appendix-models}). Skewed routing draws expert $e$ with weight $(e{+}1)^{-0.5}$.}
    \label{tab:appendix-grouped}
    \begin{tabular}{@{}lllrrrrrl@{}}
        \toprule
        \textbf{Label} & \textbf{Model} & \textbf{Proj.} & \textbf{Layer} & $E$ & $N$ & $K$ & $Q$ & \textbf{Routing} \\
        \midrule
        \texttt{G1} & Qwen3.6-35B-A3B & \texttt{gate\_up} & -- & 256 & 1024 & 2048 & 8192 & uniform \\
        \texttt{G2} &  & \texttt{down} & -- & 256 & 2048 & 512 & 2048 & uniform \\
        \texttt{G3} &  & \texttt{gate\_up} & 20 & 256 & 1024 & 2048 & 8192 & real \\
        \texttt{G4} &  & \texttt{down} & 20 & 256 & 2048 & 512 & 2048 & real \\
        \texttt{G5} &  & \texttt{gate\_up} & -- & 256 & 1024 & 2048 & 2048 & skewed \\
        \texttt{G6} &  & \texttt{down} & -- & 256 & 2048 & 512 & 2048 & skewed \\
        \texttt{G7} &  & \texttt{gate\_up} & -- & 256 & 1024 & 2048 & 8192 & skewed \\
        \texttt{G8} &  & \texttt{down} & -- & 256 & 2048 & 512 & 8192 & skewed \\
        \addlinespace[2pt]
        \texttt{G9} & Nemotron3.5-74B-A9B & \texttt{up} & 41 & 368 & 2304 & 1024 & 2048 & uniform \\
        \texttt{G10} &  & \texttt{down} & 79 & 496 & 1024 & 2560 & 2048 & uniform \\
        \texttt{G11} &  & \texttt{up} & 12 & 240 & 2048 & 1024 & 2048 & real \\
        \texttt{G12} &  & \texttt{down} & 41 & 368 & 1024 & 2304 & 2048 & real \\
        \texttt{G13} &  & \texttt{up} & 41 & 368 & 2304 & 1024 & 8192 & real \\
        \texttt{G14} &  & \texttt{down} & 12 & 240 & 1024 & 2048 & 8192 & real \\
        \texttt{G15} &  & \texttt{up} & 12 & 240 & 2048 & 1024 & 8192 & skewed \\
        \texttt{G16} &  & \texttt{down} & 12 & 240 & 1024 & 2048 & 8192 & skewed \\
        \bottomrule
    \end{tabular}
\end{table}

\begin{table}[!htb]
    \centering
    \scriptsize
    \setlength{\tabcolsep}{3pt}
    \renewcommand{\arraystretch}{1.15}
    \caption{AgentX prefix-caching prefill workloads: $Q$/$KV$ (new tokens / prefix and new tokens) of each request. Llama3.1-8B uses 8req, and the other models use 8req-long.}
    \label{tab:appendix-agentx}
    \begin{tabular}{@{}lr>{\raggedright\arraybackslash}p{0.72\columnwidth}@{}}
        \toprule
        \textbf{Workload} & BS & \textbf{Requests ($Q$/$KV$)} \\
        \midrule
        1req & 1 & 8192/46553 \\
        4req & 4 & 1792/88256, 1779/80307, 2240/65728, 2381/2944 \\
        8req & 8 & 1920/101504, 960/80960, 320/62528, 1728/45248, 704/42816, 207/41231, 1792/35520, 561/10240 \\
        8req-long & 8 & 192/228160, 887/188288, 1536/103744, 2112/99840, 1536/81280, 1600/44480, 192/43712, 137/30985 \\
        \bottomrule
    \end{tabular}
\end{table}

\begin{table}[!htb]
    \centering
    \scriptsize
    \setlength{\tabcolsep}{3pt}
    \renewcommand{\arraystretch}{1.15}
    \caption{Prefill attention (GB200 and Rubin), decode attention (GB200), and linear attention (GB200) configurations of Figure~\ref{fig:eval-operators}. BS: requests batch size; $Q$: new tokens per request; $KV$: prefix and new tokens per request (ranges over the requests of a batch). Multi-request workloads are listed in Table~\ref{tab:appendix-agentx}.}
    \label{tab:appendix-attention}
    \begin{tabular}{@{}lllrrr@{}}
        \toprule
        \textbf{Label} & \textbf{Model} & \textbf{Workload} & BS & $Q$ & $KV$ \\
        \midrule
        \multicolumn{6}{@{}l}{\textit{Prefill attention}} \\
        \texttt{A1} & Llama3.1-8B & 2K & 1 & 2048 & 2048 \\
        \texttt{A2} &  & 8K & 1 & 8192 & 8192 \\
        \texttt{A3} &  & 1req & 1 & 8192 & 46553 \\
        \texttt{A4} &  & 4req & 4 & 1779--2381 & 2944--88256 \\
        \texttt{A5} &  & 8req & 8 & 207--1920 & 10240--101504 \\
        \addlinespace[2pt]
        \texttt{A6} & Qwen3.8-27B & 2K & 1 & 2048 & 2048 \\
        \texttt{A7} &  & 8K & 1 & 8192 & 8192 \\
        \texttt{A8} &  & 1req & 1 & 8192 & 46553 \\
        \texttt{A9} &  & 4req & 4 & 1779--2381 & 2944--88256 \\
        \texttt{A10} &  & 8req-long & 8 & 137--2112 & 30985--228160 \\
        \addlinespace[2pt]
        \texttt{A11} & Qwen3.6-35B-A3B & 2K & 1 & 2048 & 2048 \\
        \texttt{A12} &  & 8K & 1 & 8192 & 8192 \\
        \texttt{A13} &  & 1req & 1 & 8192 & 46553 \\
        \texttt{A14} &  & 4req & 4 & 1779--2381 & 2944--88256 \\
        \texttt{A15} &  & 8req-long & 8 & 137--2112 & 30985--228160 \\
        \addlinespace[2pt]
        \texttt{A16} & Nemotron3.5-74B-A9B & 2K & 1 & 2048 & 2048 \\
        \texttt{A17} &  & 8K & 1 & 8192 & 8192 \\
        \texttt{A18} &  & 1req & 1 & 8192 & 46553 \\
        \texttt{A19} &  & 4req & 4 & 1779--2381 & 2944--88256 \\
        \texttt{A20} &  & 8req-long & 8 & 137--2112 & 30985--228160 \\
        \midrule
        \multicolumn{6}{@{}l}{\textit{Decode attention}} \\
        \texttt{D1} & Llama3.1-8B & -- & 1 & 1 & 8192 \\
        \texttt{D2} &  & -- & 8 & 1 & 2048 \\
        \texttt{D3} &  & -- & 64 & 1 & 8192 \\
        \addlinespace[2pt]
        \texttt{D4} & Qwen3.8-27B & -- & 1 & 1 & 2048 \\
        \texttt{D5} &  & -- & 8 & 1 & 2048 \\
        \texttt{D6} &  & -- & 64 & 1 & 2048 \\
        \addlinespace[2pt]
        \texttt{D7} & Qwen3.6-35B-A3B & -- & 1 & 1 & 2048 \\
        \texttt{D8} &  & -- & 8 & 1 & 8192 \\
        \texttt{D9} &  & -- & 64 & 1 & 2048 \\
        \addlinespace[2pt]
        \texttt{D10} & Nemotron3.5-74B-A9B & -- & 1 & 1 & 8192 \\
        \texttt{D11} &  & -- & 8 & 1 & 8192 \\
        \texttt{D12} &  & -- & 64 & 1 & 8192 \\
        \midrule
        \multicolumn{6}{@{}l}{\textit{Linear attention}} \\
        \texttt{L1} & Qwen3.8-27B & 2K & 1 & 2048 & 2048 \\
        \texttt{L2} &  & 8K & 1 & 8192 & 8192 \\
        \addlinespace[2pt]
        \texttt{L3} & Qwen3.6-35B-A3B & 2K & 1 & 2048 & 2048 \\
        \texttt{L4} &  & 8K & 1 & 8192 & 8192 \\
        \addlinespace[2pt]
        \texttt{L5} & Nemotron3.5-74B-A9B & 2K & 1 & 2048 & 2048 \\
        \texttt{L6} &  & 8K & 1 & 8192 & 8192 \\
        \bottomrule
    \end{tabular}
\end{table}

\FloatBarrier
\section{Per-Shape Planning and Ranking}
\label{sec:appendix-ranking}

\begin{table}[!htb]
    \centering
    \footnotesize
    \setlength{\tabcolsep}{2.7pt}
    \caption{Per-shape planning overhead and ranking accuracy on GB200, summarized in Table~\ref{tab:eval-ranking}.}
    \label{tab:appendix-ranking}
    \begin{tabular}{@{}lrrrrr@{}}
        \toprule
         & \multicolumn{3}{c}{\textbf{Planning overhead}} & \multicolumn{2}{c}{\textbf{Ranking}} \\
        \cmidrule(lr){2-4} \cmidrule(l){5-6}
        \textbf{Shape} & Pruned space & Autotuning & Planning & Spearman & Regret \\
        \midrule
        \texttt{M1} & 4,423 & 22\,min & 36\,ms & 0.83 & 4.41\% \\
        \texttt{M2} & 5,195 & 32\,min & 50\,ms & 0.85 & 1.34\% \\
        \texttt{M3} & 4,854 & 27\,min & 42\,ms & 0.79 & 0.74\% \\
        \texttt{M4} & 4,928 & 38\,min & 42\,ms & 0.78 & 1.36\% \\
        \midrule
        \texttt{A1} & 688 & 3\,min & 34\,ms & 0.59 & 1.86\% \\
        \texttt{A2} & 968 & 8\,min & 114\,ms & 0.62 & 0.35\% \\
        \texttt{A3} & 1,443 & 68\,min & 227\,ms & 0.91 & 0.60\% \\
        \texttt{A4} & 10,480 & 11\,h & 691\,ms & 0.87 & 0.00\% \\
        \texttt{A5} & 10,930 & 13\,h & 758\,ms & 0.90 & 2.15\% \\
        \bottomrule
    \end{tabular}
\end{table}

Table~\ref{tab:appendix-ranking} lists the per-shape results of the ranking study in \S\ref{sec:eval-model}.

%% file: pinbeat.bbl
\begin{thebibliography}{10}

\bibitem{pytorch2-asplos24}
Jason Ansel, Edward~Z. Yang, Horace He, Natalia Gimelshein, Animesh Jain,
  Michael Voznesensky, et~al.
\newblock {PyTorch 2}: Faster machine learning through dynamic {Python}
  bytecode transformation and graph compilation.
\newblock In {\em ASPLOS}, 2024.

\bibitem{meta-160mw-hpca27}
Ehsan Ardestani, Leonardo Piga, Jovan Stojkovic, Pavan Balaji, Mustafa Ozdal,
  Mihaela Dimovska, Mikel Jimenez~Fernandez, Hao Shen, Devika Vishwanath, Richa
  Mishra, Melaku Mihret, Carlos Fernandez, Valentin Andrei, Mauricio Cespedes,
  Julien Prigent, Tyler Graf, James Monahan, Parth Thakar, Ahmed Sharif, Jesik
  Min, Luka Tadic, Bin Li, Yang Xia, Shobhit Kanaujia, Kaushik Veeraraghavan,
  and Chunqiang Tang.
\newblock End-to-end power management for a 160 {MW} {AI} datacenter: From
  planning to runtime optimization.
\newblock In {\em HPCA}, 2027.

\bibitem{tvm-osdi18}
Tianqi Chen, Thierry Moreau, Ziheng Jiang, Lianmin Zheng, Eddie Yan, Haichen
  Shen, Meghan Cowan, Leyuan Wang, Yuwei Hu, Luis Ceze, Carlos Guestrin, and
  Arvind Krishnamurthy.
\newblock {TVM}: An automated end-to-end optimizing compiler for deep learning.
\newblock In {\em OSDI}, 2018.

\bibitem{autotvm-neurips18}
Tianqi Chen, Lianmin Zheng, Eddie Yan, Ziheng Jiang, Thierry Moreau, Luis Ceze,
  Carlos Guestrin, and Arvind Krishnamurthy.
\newblock Learning to optimize tensor programs.
\newblock In {\em NeurIPS}, 2018.

\bibitem{mpk-osdi26}
Xinhao Cheng, Zhihao Zhang, Yu~Zhou, Jianan Ji, Jinchen Jiang, Zepeng Zhao,
  Ziruo Xiao, Zihao Ye, Yingyi Huang, Ruihang Lai, Hongyi Jin, Bohan Hou,
  Mengdi Wu, Yixin Dong, Anthony Yip, Zihao Ye, Songting Wang, Wenqin Yang,
  Xupeng Miao, Tianqi Chen, and Zhihao Jia.
\newblock {MPK}: A compiler and runtime for mega-kernelizing tensor programs.
\newblock In {\em OSDI}, 2026.

\bibitem{pipethreader-osdi25}
Yu~Cheng, Lei Wang, Yining Shi, Yuqing Xia, Lingxiao Ma, Jilong Xue, Yang Wang,
  Zhiwen Mo, Feiyang Chen, Fan Yang, Mao Yang, and Zhi Yang.
\newblock {PipeThreader}: Software-defined pipelining for efficient {DNN}
  execution.
\newblock In {\em OSDI}, 2025.

\bibitem{cudnn-arxiv14}
Sharan Chetlur, Cliff Woolley, Philippe Vandermersch, Jonathan Cohen, John
  Tran, Bryan Catanzaro, and Evan Shelhamer.
\newblock {cuDNN}: Efficient primitives for deep learning.
\newblock {\em arXiv preprint arXiv:1410.0759}, 2014.

\bibitem{envpipe-atc23}
Sangjin Choi, Inhoe Koo, Jeongseob Ahn, Myeongjae Jeon, and Youngjin Kwon.
\newblock {EnvPipe}: Performance-preserving {DNN} training framework for saving
  energy.
\newblock In {\em ATC}, 2023.

\bibitem{power-stabilization-arxiv25}
Esha Choukse, Brijesh Warrier, Scot Heath, et~al.
\newblock Power stabilization for {AI} training datacenters.
\newblock {\em arXiv preprint arXiv:2508.14318}, 2025.

\bibitem{perseus-sosp24}
Jae-Won Chung, Yile Gu, Insu Jang, Luoxi Meng, Nikhil Bansal, and Mosharaf
  Chowdhury.
\newblock Reducing energy bloat in large model training.
\newblock In {\em SOSP}, 2024.

\bibitem{inci-mlenergy-tutorial25}
Jae-Won Chung, Ahmet Inci, and Ruofan Wu.
\newblock Energy and power as first-class {ML} design metrics.
\newblock NeurIPS Tutorial,
  \url{https://neurips.cc/virtual/2025/loc/san-diego/109589}, 2025.

\bibitem{mlenergy-benchmark-neurips25}
Jae-Won Chung, Jeff~J. Ma, Ruofan Wu, Jiachen Liu, Oh~Jun Kweon, Yuxuan Xia,
  Zhiyu Wu, and Mosharaf Chowdhury.
\newblock The {ML.ENERGY} benchmark: Toward automated inference energy
  measurement and optimization.
\newblock In {\em NeurIPS Datasets and Benchmarks}, 2025.

\bibitem{mlenergy-v3-arxiv26}
Jae-Won Chung, Ruofan Wu, Jeff~J. Ma, and Mosharaf Chowdhury.
\newblock Where do the {Joules} go? {Diagnosing} inference energy consumption.
\newblock {\em arXiv preprint arXiv:2601.22076}, 2026.

\bibitem{flashattention-neurips22}
Tri Dao, Daniel~Y. Fu, Stefano Ermon, Atri Rudra, and Christopher R{\'e}.
\newblock {FlashAttention}: Fast and memory-efficient exact attention with
  {IO}-awareness.
\newblock In {\em NeurIPS}, 2022.

\bibitem{deepgemm-github}
{DeepSeek-AI}.
\newblock {DeepGEMM}: Clean and efficient {BLAS} kernel library on {GPU}.
\newblock \url{https://github.com/deepseek-ai/DeepGEMM}, 2026.

\bibitem{input-power-scw24}
Theo Gregersen, Pratyush Patel, and Esha Choukse.
\newblock Input-dependent power usage in {GPUs}.
\newblock In {\em SC-W}, 2024.

\bibitem{he-blog24}
Horace He.
\newblock Strangely, matrix multiplications on {GPUs} run faster when given
  `predictable' data!
\newblock \url{https://www.thonking.ai/p/strangely-matrix-multiplications},
  2024.

\bibitem{cross-sm-fusion-sosp26}
Jingkai He, Guangda Sun, TianJian Li, Dong Du, Yubin Xia, and Haibo Chen.
\newblock Taming dynamism on {GPUs}: Cross-{SM} kernel fusion via {SM}
  cooperation and just-in-time reduction.
\newblock In {\em SOSP}, 2026.

\bibitem{resnet-cvpr16}
Kaiming He, Xiangyu Zhang, Shaoqing Ren, and Jian Sun.
\newblock Deep residual learning for image recognition.
\newblock In {\em CVPR}, 2016.

\bibitem{pacer-arxiv26}
Rutwik Jain, Nathaniel Morris, Yiwei Jiang, Shidhartha Das, Gary Kao, Indrani
  Paul, Shivaram Venkataraman, Srilatha Manne, and Matthew~D. Sinclair.
\newblock {PACER}: {GPU} excursion management for {ML} workloads.
\newblock {\em arXiv preprint arXiv:2611.17206}, 2026.

\bibitem{tile-selection-cgo24}
Malith Jayaweera, Martin Kong, Yanzhi Wang, and David~R. Kaeli.
\newblock Energy-aware tile size selection for affine programs on {GPUs}.
\newblock In {\em CGO}, 2024.

\bibitem{event-tensor-mlsys26}
Hongyi Jin, Bohan Hou, Guanjie Wang, Ruihang Lai, Jinqi Chen, Zihao Ye, Yaxing
  Cai, Yixin Dong, Xinhao Cheng, Zhihao Zhang, Yilong Zhao, Yingyi Huang, Lijie
  Yang, Jinchen Jiang, Gabriele Oliaro, Jianan Ji, Xupeng Miao, Vinod Grover,
  Todd~C. Mowry, Zhihao Jia, and Tianqi Chen.
\newblock {Event Tensor}: A unified abstraction for compiling dynamic
  megakernel.
\newblock In {\em MLSys}, 2026.

\bibitem{accelwattch-micro21}
Vijay Kandiah, Scott Peverelle, Mahmoud Khairy, Junrui Pan, Amogh Manjunath,
  Timothy~G. Rogers, Tor~M. Aamodt, and Nikos Hardavellas.
\newblock {AccelWattch}: A power modeling framework for modern {GPUs}.
\newblock In {\em MICRO}, 2021.

\bibitem{power-roofline-micro26}
Michael~Jaemin Kim, Doe~Hyun Yoon, Jovan Stojkovic, Gefei Zuo, Jong~Bin Lim,
  Harsha Jagannati, Zhan Shu, and Shobhit Kanaujia.
\newblock Power roofline.
\newblock In {\em MICRO}, 2026.

\bibitem{vllm-sosp23}
Woosuk Kwon, Zhuohan Li, Siyuan Zhuang, Ying Sheng, Lianmin Zheng, Cody~Hao Yu,
  Joseph~E. Gonzalez, Hao Zhang, and Ion Stoica.
\newblock Efficient memory management for large language model serving with
  {PagedAttention}.
\newblock In {\em SOSP}, 2023.

\bibitem{beam-mlsys26}
Hyunjae Lee, Sangjin Choi, Seungjae Lim, and Youngjin Kwon.
\newblock {BEAM}: Joint resource--power optimization for energy-efficient {LLM}
  inference under {SLO} constraints.
\newblock In {\em MLSys}, 2026.

\bibitem{llama3-arxiv24}
{Llama Team, AI @ Meta}.
\newblock The {Llama 3} herd of models.
\newblock {\em arXiv preprint arXiv:2407.21783}, 2024.

\bibitem{hopper-blog22}
{NVIDIA}.
\newblock {NVIDIA} {Hopper} architecture in-depth.
\newblock
  \url{https://developer.nvidia.com/blog/nvidia-hopper-architecture-in-depth/},
  2022.

\bibitem{cublas-docs}
{NVIDIA}.
\newblock {cuBLAS}.
\newblock \url{https://docs.nvidia.com/cuda/cublas/}, 2026.

\bibitem{cuda-green-contexts}
{NVIDIA}.
\newblock {CUDA} programming guide: Green contexts.
\newblock
  \url{https://docs.nvidia.com/cuda/cuda-programming-guide/04-special-topics/green-contexts.html},
  2026.

\bibitem{cutlass-github}
{NVIDIA}.
\newblock {CUTLASS}: {CUDA} templates and {Python} {DSLs} for high-performance
  linear algebra.
\newblock \url{https://github.com/NVIDIA/cutlass}, 2026.

\bibitem{rubin-blog26}
{NVIDIA}.
\newblock Inside {NVIDIA} {Rubin} {GPU} architecture: Powering the era of
  agentic {AI}.
\newblock
  \url{https://developer.nvidia.com/blog/inside-nvidia-rubin-gpu-architecture-powering-the-era-of-agentic-ai/},
  2026.

\bibitem{nemotron35-bolt-report26}
{NVIDIA}.
\newblock {Nemotron 3.5 Bolt 74B-A9B 24GB}: A hybrid vision-language model for
  local {AI}.
\newblock
  \url{https://research.nvidia.com/labs/nemotron/files/NVIDIA-Nemotron-3.5-Bolt-74B-A9B-24GB-Technical-Report.pdf},
  2026.

\bibitem{blackwell-arch}
{NVIDIA}.
\newblock {NVIDIA} {Blackwell} architecture.
\newblock
  \url{https://www.nvidia.com/en-us/data-center/technologies/blackwell-architecture/},
  2026.

\bibitem{nvml}
{NVIDIA}.
\newblock {NVIDIA Management Library} ({NVML}).
\newblock \url{https://developer.nvidia.com/management-library-nvml}, 2026.

\bibitem{ncu}
{NVIDIA}.
\newblock {NVIDIA} {Nsight Compute}.
\newblock \url{https://developer.nvidia.com/nsight-compute}, 2026.

\bibitem{nsys}
{NVIDIA}.
\newblock {NVIDIA} {Nsight Systems}.
\newblock \url{https://developer.nvidia.com/nsight-systems}, 2026.

\bibitem{llm-power-asplos24}
Pratyush Patel, Esha Choukse, Chaojie Zhang, {\'I}{\~n}igo Goiri, Brijesh
  Warrier, Nithish Mahalingam, and Ricardo Bianchini.
\newblock Characterizing power management opportunities for {LLMs} in the
  cloud.
\newblock In {\em ASPLOS}, 2024.

\bibitem{muserve-atc24}
Haoran Qiu, Weichao Mao, Archit Patke, Shengkun Cui, Saurabh Jha, Chen Wang,
  Hubertus Franke, Zbigniew Kalbarczyk, Tamer Ba{\c s}ar, and Ravishankar~K.
  Iyer.
\newblock Power-aware deep learning model serving with {$\mu$-Serve}.
\newblock In {\em ATC}, 2024.

\bibitem{qwen36-hf26}
{Qwen Team}.
\newblock {Qwen3.6-35B-A3B}.
\newblock \url{https://huggingface.co/Qwen/Qwen3.6-35B-A3B}, 2026.

\bibitem{qwen38-hf26}
{Qwen Team}.
\newblock {Qwen3.8-27B}.
\newblock \url{https://huggingface.co/Qwen/Qwen3.8-27B}, 2026.

\bibitem{flipflop-icse26}
Saurabhsingh Rajput, Alexander Brandt, Vadim Elisseev, and Tushar Sharma.
\newblock {FlipFlop}: A static analysis-based energy optimization framework for
  {GPU} kernels.
\newblock In {\em ICSE}, 2026.

\bibitem{agentx-semianalysis26}
{SemiAnalysis}.
\newblock {AgentX} v1.0 methodology.
\newblock \url{https://inferencex.semianalysis.com/infx/agentx}, 2026.

\bibitem{welder-osdi23}
Yining Shi, Zhi Yang, Jilong Xue, Lingxiao Ma, Yuqing Xia, Ziming Miao, Yuxiao
  Guo, Fan Yang, and Lidong Zhou.
\newblock {Welder}: Scheduling deep learning memory access via tile-graph.
\newblock In {\em OSDI}, 2023.

\bibitem{enertune-sosp26}
Prasoon Sinha, Dimitrios Liakopoulos, Nathan Lemma, and Neeraja~J. Yadwadkar.
\newblock Beyond utilization: Energy-conscious {GPU} sharing for inference
  serving.
\newblock In {\em SOSP}, 2026.

\bibitem{twill-osdi26}
Rupanshu Soi, Rohan Yadav, Fredrik Kjolstad, Alex Aiken, Maryam~Mehri Dehnavi,
  Michael Garland, and Michael Bauer.
\newblock Optimal software pipelining and warp specialization for {Tensor Core}
  {GPUs}.
\newblock In {\em OSDI}, 2026.

\bibitem{thunderkittens-iclr25}
Benjamin~F. Spector, Simran Arora, Aaryan Singhal, Arjun Parthasarathy,
  Daniel~Y. Fu, and Christopher R{\'e}.
\newblock {ThunderKittens}: Simple, fast, and adorable {AI} kernels.
\newblock In {\em ICLR}, 2025.

\bibitem{dynamollm-hpca25}
Jovan Stojkovic, Chaojie Zhang, {\'I}{\~n}igo Goiri, Josep Torrellas, and Esha
  Choukse.
\newblock {DynamoLLM}: Designing {LLM} inference clusters for performance and
  energy efficiency.
\newblock In {\em HPCA}, 2025.

\bibitem{triton-mapl19}
Philippe Tillet, H.~T. Kung, and David Cox.
\newblock {Triton}: An intermediate language and compiler for tiled neural
  network computations.
\newblock In {\em MAPL}, 2019.

\bibitem{wattchmen-ics26}
Brandon Tran, Matthias Maiterth, Woong Shin, Matthew~D. Sinclair, and Shivaram
  Venkataraman.
\newblock {Wattchmen}: Watching the {Wattchers} -- high fidelity, flexible
  {GPU} energy modeling.
\newblock In {\em ICS}, 2026.

\bibitem{vllm-github}
{vLLM Project}.
\newblock {vLLM}: A high-throughput and memory-efficient inference and serving
  engine for {LLMs}.
\newblock \url{https://github.com/vllm-project/vllm}, 2026.

\bibitem{tilelang-iclr26}
Lei Wang, Yu~Cheng, Yining Shi, Zhiwen Mo, Zhengju Tang, Wenhao Xie, Tong Wu,
  Lingxiao Ma, Yuqing Xia, Jilong Xue, Fan Yang, and Zhi Yang.
\newblock {TileLang}: Bridge programmability and performance in modern neural
  kernels.
\newblock In {\em ICLR}, 2026.

\bibitem{mirage-osdi25}
Mengdi Wu, Xinhao Cheng, Shengyu Liu, Chunan Shi, Jianan Ji, Man~Kit Ao,
  Praveen Velliengiri, Xupeng Miao, Oded Padon, and Zhihao Jia.
\newblock {Mirage}: A multi-level superoptimizer for tensor programs.
\newblock In {\em OSDI}, 2025.

\bibitem{kareus-osdi26}
Ruofan Wu, Jae-Won Chung, and Mosharaf Chowdhury.
\newblock {Kareus}: Joint reduction of dynamic and static energy in large model
  training.
\newblock In {\em OSDI}, 2026.

\bibitem{flashinfer-mlsys25}
Zihao Ye, Lequn Chen, Ruihang Lai, Wuwei Lin, Yineng Zhang, Stephanie Wang,
  Tianqi Chen, Baris Kasikci, Vinod Grover, Arvind Krishnamurthy, and Luis
  Ceze.
\newblock {FlashInfer}: Efficient and customizable attention engine for {LLM}
  inference serving.
\newblock In {\em MLSys}, 2025.

\bibitem{flashlight-mlsys26}
Bozhi You, Irene Wang, Zelal~Su Mustafaoglu, Abhinav Jangda, Ang{\'e}lica
  Moreira, Roshan Dathathri, Divya Mahajan, and Keshav Pingali.
\newblock {Flashlight}: {PyTorch} compiler extensions to accelerate attention
  variants.
\newblock In {\em MLSys}, 2026.

\bibitem{zeus-nsdi23}
Jie You, Jae-Won Chung, and Mosharaf Chowdhury.
\newblock {Zeus}: Understanding and optimizing {GPU} energy consumption of
  {DNN} training.
\newblock In {\em NSDI}, 2023.

\bibitem{flashattention4-mlsys26}
Ted Zadouri, Markus Hoehnerbach, Jay Shah, Vijay Thakkar, and Tri Dao.
\newblock {FlashAttention-4}: Algorithm and kernel pipelining co-design for
  asymmetric hardware scaling.
\newblock In {\em MLSys}, 2026.

\bibitem{lmsyschat-iclr24}
Lianmin Zheng, Wei-Lin Chiang, Ying Sheng, Tianle Li, Siyuan Zhuang, Zhanghao
  Wu, Yonghao Zhuang, Zhuohan Li, Zi~Lin, Eric~P. Xing, Joseph~E. Gonzalez, Ion
  Stoica, and Hao Zhang.
\newblock {LMSYS-Chat-1M}: A large-scale real-world {LLM} conversation dataset.
\newblock In {\em ICLR}, 2024.

\bibitem{tritondistributed-arxiv25}
Size Zheng, Wenlei Bao, Qi~Hou, Xuegui Zheng, Jin Fang, Chenhui Huang, Tianqi
  Li, Haojie Duanmu, Renze Chen, Ruifan Xu, Yifan Guo, Ningxin Zheng, Ziheng
  Jiang, Xinyi Di, Dongyang Wang, Jianxi Ye, Haibin Lin, Li-Wen Chang, Liqiang
  Lu, Yun Liang, Jidong Zhai, and Xin Liu.
\newblock {Triton-distributed}: Programming overlapping kernels on distributed
  {AI} systems with the {Triton} compiler.
\newblock {\em arXiv preprint arXiv:2504.19442}, 2025.

\bibitem{roller-osdi22}
Hongyu Zhu, Ruofan Wu, Yijia Diao, Shanbin Ke, Haoyu Li, Chen Zhang, Jilong
  Xue, Lingxiao Ma, Yuqing Xia, Wei Cui, Fan Yang, Mao Yang, Lidong Zhou, Asaf
  Cidon, and Gennady Pekhimenko.
\newblock {ROLLER}: Fast and efficient tensor compilation for deep learning.
\newblock In {\em OSDI}, 2022.

\end{thebibliography}
